\pdfoutput=1
\documentclass[letterpaper, 10pt, journal, twoside]{IEEEtran}  %

\IEEEoverridecommandlockouts                              %
\usepackage{graphicx}
\usepackage{tikz}
\usetikzlibrary{arrows.meta,shapes.geometric,positioning,fit,backgrounds,calc}
\usepackage{tikz-3dplot} %
\usepackage[font=footnotesize,labelsep=period]{caption}
\usepackage{subfig}
\usepackage{amsmath} %
\usepackage{amssymb}  %
\usepackage{bm}
\usepackage{dsfont}
\usepackage{xcolor}
\usepackage{algorithm}
\usepackage{algpseudocode}
\usepackage{booktabs}
\usepackage{multirow}
\usepackage{tabularx}
\usepackage{paralist}
\usepackage[hidelinks]{hyperref}

\newcommand{\Tr}{^{\top}}
\newcommand{\sphys}{s^{\mathrm{phys}}}
\newcommand{\stask}{s^{\mathrm{task}}}
\newcommand{\sV}{s^{\mathrm{V}}}
\newcommand{\sI}{s^{\mathrm{I}}}
\title{Generalizable Racing at the Limit Directly from Hardware Interaction via Reinforcement Learning}

\author{Devdutt Subhasish, Henrik Hose, Bernd Frauenknecht, and Sebastian Trimpe%
\thanks{Manuscript received: July 10, 2026; Revised October 13, 2026; Accepted December 14, 2026.}%
\thanks{This paper was recommended for publication by Editor Sehoon Ha upon evaluation of the Associate Editor and Reviewers' comments. This work has been supported by the German Federal Ministry of Research, Technology and Space (BMFTR) under the Robotics Institute Germany (RIG) and the German Research Foundation (DFG) within the RTG 2236/2 (UnRAVeL). We thank the NHR4CES at RWTH Aachen for computing resources (p0022301).}%
\thanks{All authors are with the Institute for Data Science in Mechanical Engineering (DSME), RWTH Aachen University, 52062 Aachen, Germany {\tt\small firstname.lastname@dsme.rwth-aachen.de}}%
\thanks{Digital Object Identifier (DOI): see top of this page.}
}

\begin{document}
\bstctlcite{IEEEexample:BSTcontrol}

\maketitle

\begin{abstract}
Reinforcement learning (RL) is a popular method for pushing agile robots to their performance limits.
Most RL approaches train policies in randomized simulation and deploy them on hardware.
However, doing so requires substantial engineering to design accurate simulators and domain randomization strategies that capture complex near-limit dynamics. 
In this work, we instead learn aggressive, generalizable racing directly from hardware interaction on a challenging, unstable platform, the Mini Wheelbot.
Central to our approach is Infoprop Dyna, a recent model-based RL algorithm whose principled uncertainty quantification yields reliable long-horizon rollouts.
This enables us to treat the learned dynamics model as a trusted simulator.
Therefore, we can readily adopt strategies from the sim-to-real playbook, such as task context randomization and large-scale parallelization.
We introduce a model-based data augmentation scheme that exploits the system's dynamics invariances to generalize beyond the strict support of real-world data.
From just nine minutes of hardware interaction on a single track, we achieve more than three times the average speed of a joystick-driven nonlinear model predictive controller.
The learned policy generalizes to tracks never seen in the real world, discovering aggressive corner-braking strategies absent from this operator-driven controller.
It also outperforms model-based and model-free RL baselines given the same amount of hardware interaction.
We release our large-scale parallel training pipeline as an open-source, robot-agnostic library, along with training and evaluation videos: \url{https://github.com/dsubhasish09/Infoprop-JAX}.
\end{abstract}

\begin{IEEEkeywords}
Reinforcement learning, underactuated robots, machine learning for robot control.\begin{tikzpicture}[remember picture,overlay]
\node[anchor=south,yshift=14pt] at (current page.south) {\fbox{\parbox{\dimexpr\textwidth-2\fboxsep-2\fboxrule\relax}{\normalfont\fontsize{6.0}{7.2}\selectfont \copyright{} 2026 IEEE. Personal use of this material is permitted. Permission from IEEE must be obtained for all other uses, in any current or future media, including reprinting/republishing this material for advertising or promotional purposes, creating new collective works, for resale or redistribution to servers or lists, or reuse of any copyrighted component of this work in other works.}}};
\end{tikzpicture}%
\end{IEEEkeywords}

\section{Introduction}
\label{sec:intro}
\IEEEPARstart{R}{einforcement} learning (RL) has shown great potential in agile robotics~\cite{kaufmann_champion-level_2023, rudin_learning_2022}.
The dominant paradigm in RL for robotics is training in simulation and transferring to the real world.
Such approaches rely on carefully engineered physics simulators, domain randomization, and large-scale parallel training~\cite{rudin_learning_2022, tang_deep_2024}.
While effective, adapting this pipeline to new systems is time-consuming.
Such policies often cannot exploit subtle, hard-to-model dynamics for peak performance.

Real-world RL (i.e., learning purely from interaction with the physical system) in aggressive regimes is rarely attempted because data collection poses significant physical risk.
Since every transition is costly to collect, sample efficiency becomes paramount.
Model-based RL (MBRL)~\cite{chua_deep_2018, frauenknecht_macura_2024} addresses this by cheaply querying a learned dynamics model to augment real data.
However, such learned models are accurate only within the support of their training data~\cite{frauenknecht_macura_2024}.
Moreover, model errors compound over long horizons~\cite{frauenknecht_rollouts_2025}, eroding the models' ability to capture the long-term consequences of the agent's actions.
These issues limit MBRL's ability to learn generalizable aggressive behaviors, which require both diverse data and accurate long-horizon predictions.

\begin{figure*}[t]
  \centering
  \definecolor{greenfill}{HTML}{DDEBCE}\definecolor{greendraw}{HTML}{57AB27} %
  \definecolor{bluefill}{HTML}{C7DDF2}\definecolor{bluedraw}{HTML}{00549F}   %
  \definecolor{purpfill}{HTML}{E5C5C0}\definecolor{purpdraw}{HTML}{A11035}   %
  \definecolor{pinkfill}{HTML}{BFD0D1}\definecolor{pinkdraw}{HTML}{006165}   %
  \definecolor{rolldraw}{HTML}{612158}                                       %
  \definecolor{evaldraw}{HTML}{F6A800}                                       %
  \definecolor{bluetint}{HTML}{E8F1FA}  %
  \definecolor{petroltint}{HTML}{E6ECEC}%
  \definecolor{orangetint}{HTML}{FFF7EA}%
  \DeclareRobustCommand{\csq}[1]{\textcolor{#1}{\rule[-0.05ex]{1.1ex}{1.1ex}}}
  \DeclareRobustCommand{\csqh}[1]{{\setlength{\fboxsep}{0pt}\setlength{\fboxrule}{0.2ex}%
    \textcolor{#1}{\fbox{\rule[-0.05ex]{0pt}{0.7ex}\rule{0.7ex}{0pt}}}}}
  \newcommand{\mlpglyph}[4][1]{%
    \pgfmathsetmacro{\mlplw}{0.9*#1}%
    \begin{scope}[shift={(#2,#3)},scale=#1,line width=\mlplw pt]
      \foreach \yi in {-22,0,22}{\foreach \yh in {-33,-11,11,33}{\draw[#4,opacity=0.5] (-50,\yi)--(0,\yh);}}%
      \foreach \yh in {-33,-11,11,33}{\foreach \yo in {-11,11}{\draw[#4,opacity=0.5] (0,\yh)--(50,\yo);}}%
      \foreach \yi in {-22,0,22}{\fill[white](-50,\yi)circle(7);\draw[#4](-50,\yi)circle(7);}%
      \foreach \yh in {-33,-11,11,33}{\fill[white](0,\yh)circle(7);\draw[#4](0,\yh)circle(7);}%
      \foreach \yo in {-11,11}{\fill[white](50,\yo)circle(7);\draw[#4](50,\yo)circle(7);}%
    \end{scope}}
  \newcommand{\mlpghost}[4][1]{%
    \pgfmathsetmacro{\mlplw}{0.9*#1}%
    \begin{scope}[shift={(#2,#3)},scale=#1,line width=\mlplw pt]
      \foreach \yi in {-22,0,22}{\fill[white](-50,\yi)circle(7);\draw[#4](-50,\yi)circle(7);}%
      \foreach \yh in {-33,-11,11,33}{\fill[white](0,\yh)circle(7);\draw[#4](0,\yh)circle(7);}%
      \foreach \yo in {-11,11}{\fill[white](50,\yo)circle(7);\draw[#4](50,\yo)circle(7);}%
    \end{scope}}
  \resizebox{0.95\linewidth}{!}{%
  \begin{tikzpicture}[x=0.01cm,y=0.01cm,
      labf/.style={font=\fontsize{17}{20}\bfseries\selectfont},
      titf/.style={font=\fontsize{18}{21}\bfseries\selectfont},
      arrf/.style={font=\fontsize{18}{21}\bfseries\selectfont},
      sublab/.style={font=\fontsize{15}{18}\bfseries\selectfont},
      photo/.style={anchor=center,inner sep=0,draw=black!55,line width=1.4pt},
      paneltab/.style={rounded corners=6pt,inner xsep=10pt,inner ysep=6pt,
        text=white,font=\fontsize{22}{26}\bfseries\selectfont,anchor=west},
      ebox/.style={rounded corners=10pt,draw,line width=2.5pt,
        minimum width=3.7cm,minimum height=3.5cm,align=center,
        text width=3.3cm,labf,inner sep=1pt},
      buf/.style={cylinder,shape border rotate=90,aspect=0.16,draw,
        line width=2.5pt,minimum width=4.5cm,minimum height=3.6cm,align=center,
        text width=3.6cm,labf,inner sep=1pt},
      blk/.style={-{Stealth[length=13pt,width=11pt]},line width=3pt,black},
      ]
    \draw[rounded corners=20pt,line width=3pt,draw=bluedraw!65,fill=bluetint]
      (-910,30) rectangle (2320,-1680);                 %
    \draw[rounded corners=20pt,line width=3pt,draw=evaldraw!75,fill=orangetint]
      (2360,30) rectangle (5010,-1680);                 %
    \node[paneltab,fill=bluedraw] at (-890,30) {Dyna-Style Learning Loop};
    \node[paneltab,fill=evaldraw] at (2380,30) {Zero-Shot Generalization};
    \node[photo] at (3035,-431.5)  {\includegraphics[width=12.5cm]{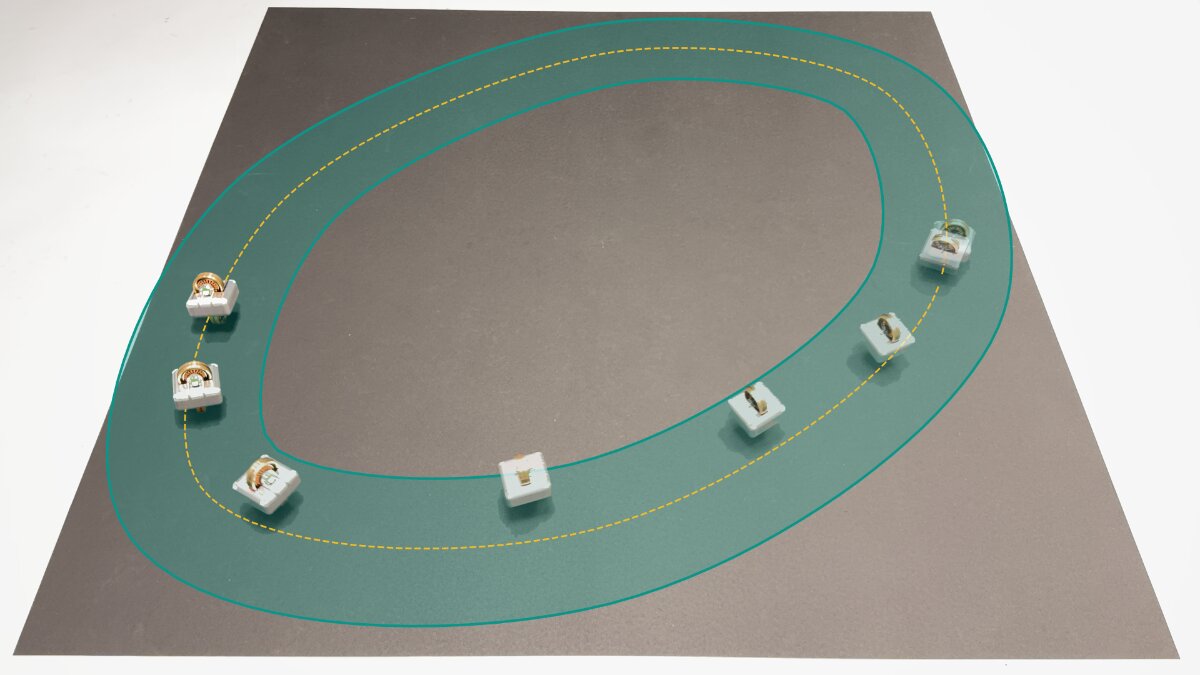}};
    \node[photo] at (4335,-431.5)  {\includegraphics[width=12.5cm]{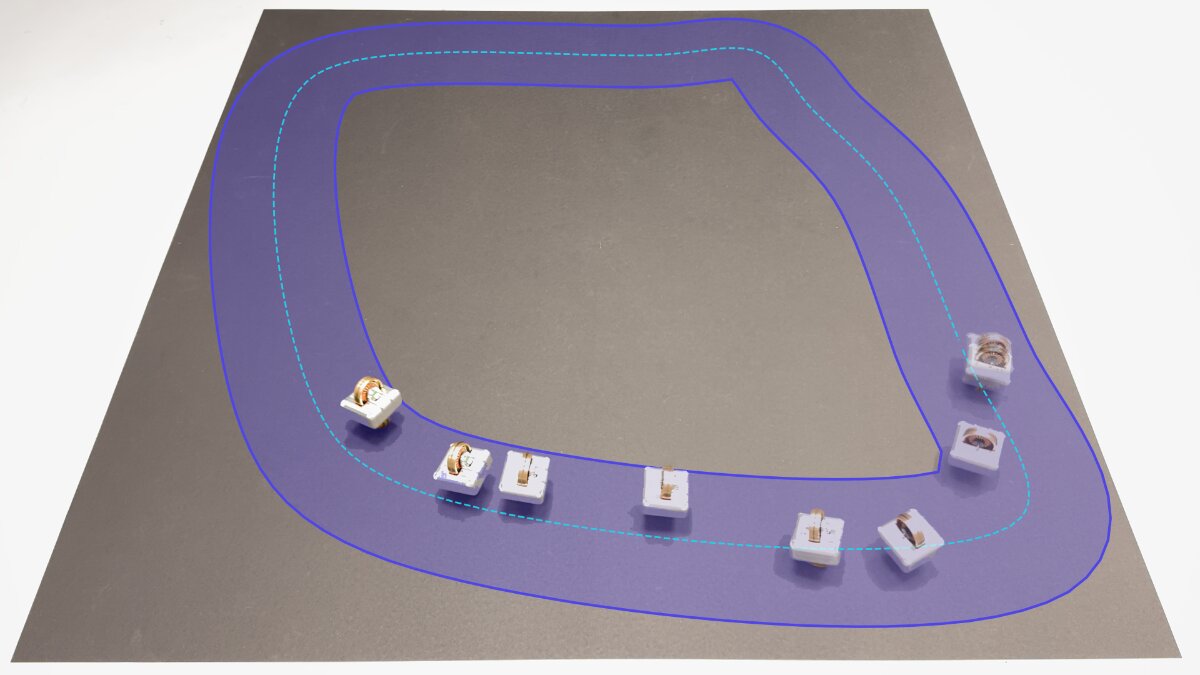}};
    \node[photo] at (3035,-1214.5) {\includegraphics[width=12.5cm]{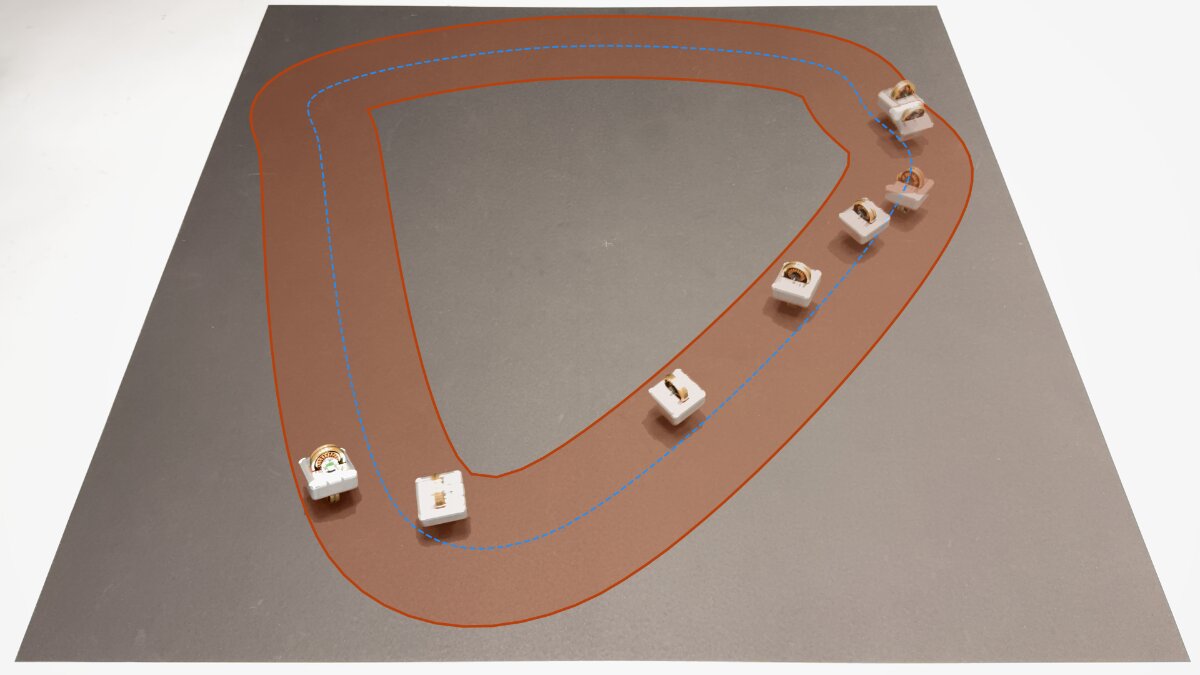}};
    \node[photo] at (4335,-1214.5) {\includegraphics[width=12.5cm]{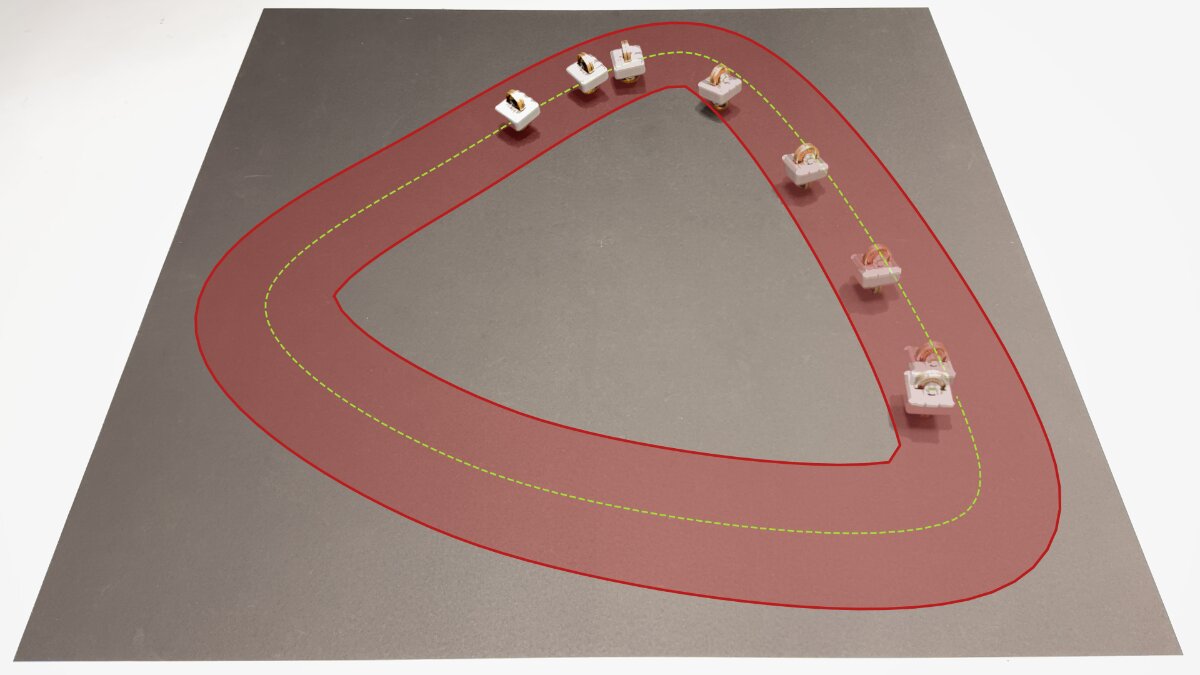}};
    \node[photo] (train) at (-225,-474)
      {\includegraphics[width=12.6cm]{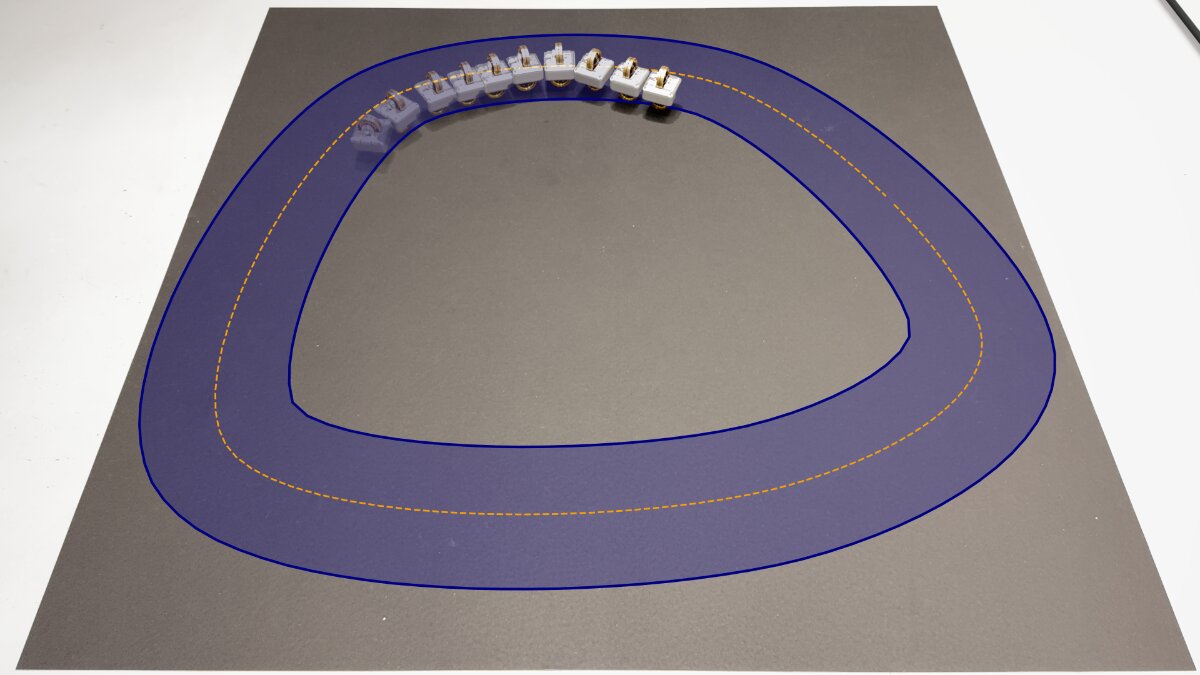}};
    \node[titf] at (-225,-75) {Data Collection on a Single Track};
    \node[buf,fill=greenfill,draw=greendraw] (realexp) at (940,-250)
      {Real Experience};
    \node[ebox,fill=bluefill,draw=bluedraw,minimum width=4.0cm,
      minimum height=4.0cm,text depth=2.2cm] (dynmodel) at (1780,-250)
      {Dynamics Model};
    \node[ebox,fill=purpfill,draw=purpdraw,
      text depth=2.0cm] (policy) at (-225,-1470) {Policy};
    \mlpglyph[1.6]{1815}{-300}{bluedraw!30}
    \mlpglyph[1.6]{1780}{-326}{bluedraw!55}
    \mlpglyph[1.6]{1745}{-352}{bluedraw}
    \mlpglyph[1.85]{-225}{-1512}{purpdraw}
    \node[buf,fill=pinkfill,draw=pinkdraw]   (mbexp) at (1360,-1470)
      {Model-Based Experience};
    \draw[rounded corners=10pt,line width=2.5pt,rolldraw] (445,-540) rectangle (2275,-1140);
    \node[titf] at (1360,-598)
      {Large-Scale Parallel Long-Horizon Rollouts via Infoprop};
    \node[font=\fontsize{13}{15}\itshape\selectfont] at (1360,-655)
      {from augmented initial states and on tracks never driven on hardware};
    \node[anchor=center,inner sep=0] (rollouts) at (1360,-895)
      {\includegraphics[width=17.4cm]{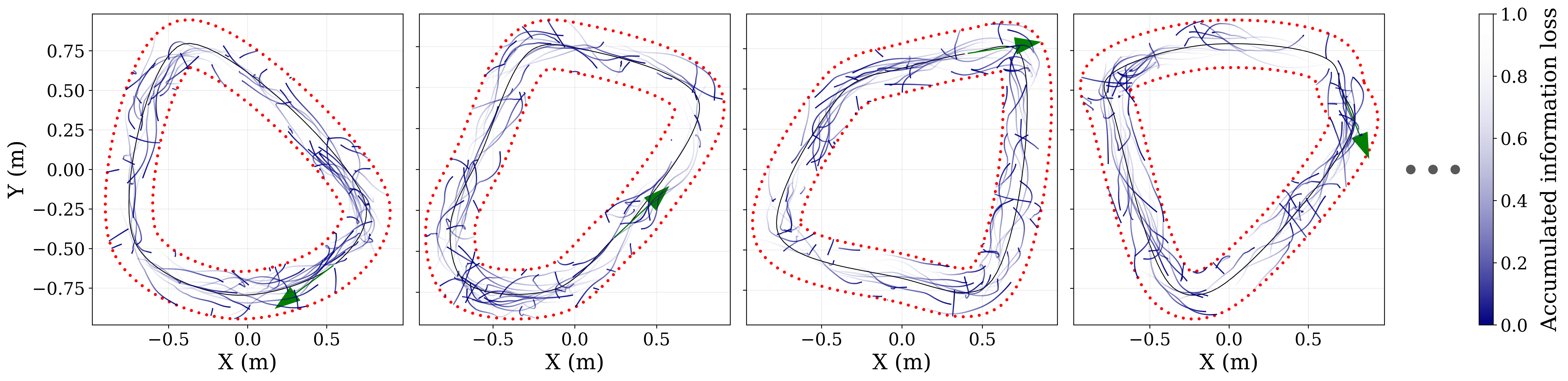}};
    \draw[blk] (train.east) -- ++(80,0) |- (realexp.west);
    \draw[blk] (realexp.east) -- (dynmodel.west);
    \draw[blk] (realexp.south) -- (940,-540);
    \draw[blk] (dynmodel.south) -- (1780,-540);
    \draw[blk] (1360,-1140) -- (mbexp.north);
    \draw[blk] (mbexp.west) -- (policy.east);
    \draw[blk] (policy.north) -- (train.south);
    \node[arrf,align=center,fill=bluetint,inner sep=2pt] at (1360,-250)
      {Supervised\\Learning};
    \node[arrf,fill=bluetint,inner sep=2pt] at (560,-1470)
      {Off-Policy Reinforcement Learning};
    \draw[-{Stealth[length=2.8mm]},line width=2pt,bluedraw]
      ([shift=(245:68)]102,-985) arc[start angle=245,end angle=-35,radius=68];
    \node[bluedraw,font=\fontsize{15}{18}\bfseries\selectfont] at (102,-1108)
      {repeat until convergence};
    \draw[blk] (705,-1680) |- (3685,-1800) -- (3685,-1680);
    \node[titf,fill=white,inner sep=3pt] at (2210,-1800) {Final Policy};
  \end{tikzpicture}}
  \caption{Schematic overview of our approach on the Mini Wheelbot~\cite{hose_mini_2025} racing task.
  Data from a fixed track (upper left) is stored as real experience~(\csq{greendraw}) that is used to train an uncertainty-aware dynamics model~(\csq{bluedraw}).
  Model rollouts start from real states transformed via known dynamics invariances and placed on randomized tracks.
  Infoprop~(\csqh{rolldraw})~\cite{frauenknecht_rollouts_2025} tracks the model uncertainty, truncating rollouts that become unreliable.
  This produces the model-based experience~(\csq{pinkdraw}) on which we train an RL policy~(\csq{purpdraw}).
  The policy is redeployed on the robot, and the process repeats until convergence.
  The final policy reaches near-limit performance across tracks (right), including a challenging triangular track (lower right) whose sharp left-hand corners are absent from the training track.
  Each track panel shows a real-world photograph with the robot overlaid at equal time intervals over the same $6~\mathrm{s}$ window, so wider spacing means higher speed.
  }
  \label{fig:teaser}
\end{figure*}

In this work, we leverage uncertainty-aware MBRL to learn near-limit racing directly from hardware interaction on the Mini Wheelbot~\cite{hose_mini_2025}, a challenging, underactuated, and unstable platform.
Our approach builds on the recently proposed Infoprop Dyna algorithm~\cite{frauenknecht_rollouts_2025}, which achieves reliable long-horizon predictions in simulated benchmarks via uncertainty-aware model rollouts.
Its principled uncertainty quantification lets us treat the learned dynamics model as a trusted simulator.
This, in turn, allows us to adopt strategies from the sim-to-real playbook, such as task context randomization and large-scale parallelization.
From just nine minutes of real-world interaction on a single track, we achieve more than three times the average speed of a joystick-driven nonlinear model predictive controller (MPC), while generalizing zero-shot to tracks never experienced on hardware.
We also outperform model-based and model-free RL baselines given the same amount of hardware interaction.
Our approach is summarized in Fig.~\ref{fig:teaser}.
Our main contributions are:
\begin{compactenum}
    \item to our knowledge, the first demonstration of MBRL learning near-limit behaviors solely from real-world interaction, on a dynamically unstable platform, with zero-shot generalization to scenarios never seen on hardware;
    \item a model-based data augmentation scheme that combines dynamics invariances with task context randomization to generalize beyond the strict support of real-world data; %
    \item a large-scale parallel implementation, Infoprop-JAX, which has a robot-agnostic interface and reduces training time, enabling rapid iteration and deployment.
\end{compactenum}

\section{Related Work}
\label{sec:related_work}
We begin by reviewing sim-to-real RL, real-world RL, MBRL on real robots, and alternative approaches to racing.

\subsection{Sim-to-Real Reinforcement Learning}
The common approach for high-performance robotic RL is sim-to-real transfer via system identification combined with dynamics randomization~\cite{Tan2018, Hwangbo2019}, memory-based policies~\cite{Siekmann2020}, and online adaptation~\cite{Kumar2021}.
Large-scale parallel simulation has reduced training time to minutes~\cite{rudin_learning_2022}, enabling champion-level drone racing~\cite{kaufmann_champion-level_2023} and humanoid locomotion~\cite{Radosavovic2023Mar}.
However, reliable transfer incurs significant development cost, spanning system-specific actuator networks~\cite{Hwangbo2019}, aerodynamic simulators~\cite{kaufmann_champion-level_2023}, and randomization strategies~\cite{Xie2020Nov}, especially for near-limit behaviors~\cite{loquercio_high_speed_2021, Margolis2022May, hoeller_anymal_parkour_2024}.

\subsection{Real-World Model-Free Reinforcement Learning}
A smaller body of work learns directly from real-world interaction.
Early demonstrations showed that quadrupedal walking can be learned on hardware with safety-aware setups~\cite{Ha2020}.
Smith et al.~\cite{smith_walk_2022} demonstrated that a quadruped can learn to walk from scratch in roughly 20 minutes using a model-free approach with high update-to-data ratios.
Similar approaches have learned omnidirectional quadruped locomotion within minutes~\cite{bohlinger_gait_2025} and improved the lap times of a race car via onboard residual RL~\cite{hildisch_drive_2025}.
While these results show that real-world learning can be faster than previously assumed, existing demonstrations typically remain in conservative regimes or refine a well-tuned base controller~\cite{hildisch_drive_2025}.
To find the limit of stability, the agent must explore complex dynamics, occasionally fail, and learn to avoid similar failures in the future.
Model-free RL's sample inefficiency remains a bottleneck here.

\subsection{Model-Based Reinforcement Learning on Real Robots}
MBRL improves sample efficiency by learning dynamics models that can be queried cheaply to generate synthetic experience.
Lambert et al.~\cite{Lambert2019} learned a quadrotor dynamics model for stabilization from minutes of flight data.
Rothfuss et al.~\cite{rothfuss_bridging_2024} trained a policy on a learned race car model for a parking maneuver that induces drifting, but their model relies on a pre-existing simulator as a prior, which our approach does not require.
World-model approaches have enabled on-hardware learning of standing, walking, and recovery for quadrupeds within about an hour~\cite{Wu2023Mar}, and data-augmented methods have solved tasks such as labyrinth navigation~\cite{Bi2023}.
Online dynamics learning has been applied to end-effector trajectory tracking~\cite{nan_efficient_mbrl_2025}.
MBRL policies trained in simulation can yield agile flight in hardware-in-the-loop experiments~\cite{romero_dream_2025}, and a differentiable world model fit to simulator data has scaled humanoid whole-body control~\cite{liao_supermimic_2026}.
The work closest to ours is RWM-U~\cite{li_rwmu_2025}, which also employs uncertainty-aware world models for long-horizon rollouts.
However, RWM-U learns offline from mixed simulation and real-world data, rather than from online hardware interaction.
Thus, to the best of our knowledge, there are no demonstrations of MBRL learning near-limit behaviors solely from real-world interaction, without simulation data or simulator priors.
Exploiting symmetries and invariances is a well-established way to improve data efficiency in RL, e.g., through data augmentation~\cite{lin_invariant_2020, Bi2023, Frauenknecht2023DataefficientDR}.
We build on this idea in MBRL, combining dynamics invariances with task context randomization to start model rollouts in scenarios beyond the support of the collected data, while keeping the model inputs within it.

\subsection{Alternative Approaches to Racing}
Iterative learning control~\cite{kapania_path_2015} and learning MPC~\cite{xue_learning_2024} alternate between hardware laps and controller refinement, similar to our collect-train-deploy loop.
However, they refine a controller or nominal model for a fixed track, whereas we learn the full dynamics from scratch and generalize across tracks.
Learned dynamics models can also be used for online planning, e.g., learning-based MPC~\cite{kabzan_learning_2019} and model predictive path integral (MPPI) control for agile driving~\cite{xiao_anycar_2025, kalaria_agile_2025}.
Such planners handle constraints naturally but must optimize at every control step on the robot.
We instead train a policy between rounds, which requires no optimization on the robot.

\section{The Mini Wheelbot Racing Task}
\label{sec:learning_to_race}
The Mini Wheelbot poses key challenges in robotics, such as fast nonlinear dynamics and underactuation.
Racing pushes this already difficult system to the limits of its stability.
This makes Mini Wheelbot racing a prototypical example of high-performance robotic tasks, as explained below.
\begin{figure}[t]
  \centering
  \tdplotsetmaincoords{60}{45}%
  \resizebox{0.90\linewidth}{!}{%
  \begin{tikzpicture}[x=0.01cm,y=0.01cm,>={Stealth[scale=1.3]},
      axred/.style={red},axblue/.style={blue},axgreen/.style={green!60!black},
      trackc/.style={color={rgb,255:red,106;green,61;blue,154}}, %
      lab/.style={font=\fontsize{14.7}{18}\selectfont,inner sep=1pt},
      leader/.style={line width=2pt,black,opacity=0.5},
      rotc/.style={line width=1.7pt,black}]
    \def\curlscale{5.7}%
    \newcommand{\curl}[4]{%
      \begin{scope}[shift={(#1,#2)}]\begin{scope}[tdplot_main_coords,scale=\curlscale]%
        #3%
        \tdplotdrawarc[tdplot_rotated_coords]{(0,0,0)}{#4}{225}{-100}{}{}%
      \end{scope}\end{scope}}
    \newcommand{\curlf}[4]{%
      \begin{scope}[shift={(#1,#2)}]\begin{scope}[tdplot_main_coords,scale=\curlscale]%
        #3%
        \tdplotdrawarc[tdplot_rotated_coords]{(0,0,0)}{#4}{-100}{225}{}{}%
      \end{scope}\end{scope}}
    \node[anchor=north west,inner sep=0] at (-400,10)
      {\includegraphics[width=12cm]{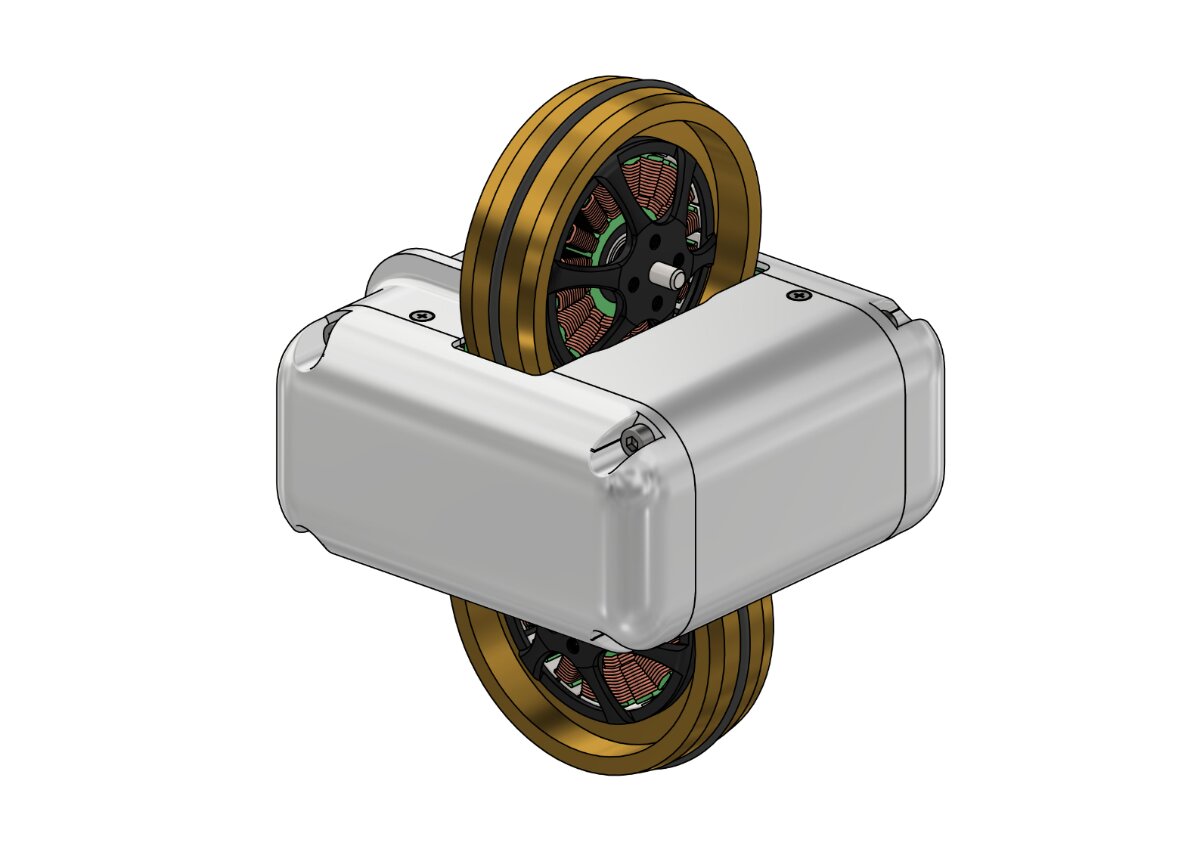}};
    \fill[trackc] (142,-1021) circle (6);
    \fill[trackc] (118,-1023) circle (6);
    \fill[trackc] (94,-1024) circle (6);
    \fill[trackc] (1276,188) circle (6);
    \fill[trackc] (1273,212) circle (6);
    \fill[trackc] (1270,235) circle (6);
    \draw[trackc,line width=1.7pt] (170,-1020) -- (980,-980);
    \draw[trackc,line width=1.7pt] (980,-980) -- (1360,-440);
    \draw[trackc,line width=1.7pt] (1360,-440) -- (1280,160);
    \fill[trackc] (170,-1020) circle (8);
    \fill[trackc] (980,-980) circle (8);
    \fill[trackc] (1360,-440) circle (8);
    \fill[trackc] (1280,160) circle (8);
    \draw[leader] (220,-400) -- (220.4,-760.04);
    \draw[leader,->] (220.4,-760.04) -- (240,-1020);
    \draw[leader,->] (220.4,-760.04) -- (980,-980);
    \draw[leader,->] (220.4,-760.04) -- (1350,-440);
    \draw[leader,->] (220.4,-760.04) -- (1270,150);
    \draw[leader,->] (-530,-806.67) -- (220,-400);
    \draw[leader] (220.4,-760.04) -- (867,-1074);
    \draw[leader] (-232,-818.92) -- (220.2,-605.2);
    \draw[leader] (-311,-36) -- (248,-267);
    \draw[leader,->] (220,-398) -- (826,-454);
    \draw[axred,line width=2pt,->] (220,-400) -- (700,-609);
    \draw[axblue,line width=2pt,->] (220,-400) -- (220.4,170);
    \draw[axgreen,line width=2pt,->] (220,-399.92) -- (662,-191);
    \draw[axred,line width=2pt,->] (-530,-806.67) -- (-670,-920);
    \draw[axgreen,line width=2pt,->] (-530,-806.67) -- (-290,-806.67);
    \draw[axblue,line width=2pt,->] (-530,-806.67) -- (-530,-610);
    \begin{scope}[every path/.style={line width=1.7pt,black,-{Stealth[length=1.6mm]}}]
      \curlf{220.4}{-25}{\tdplotsetrotatedcoords{0}{0}{0}}{0.11}  %
      \curlf{545}{-246}{\tdplotsetthetaplanecoords{0}}{0.11}      %
      \curl{522}{-532}{\tdplotsetthetaplanecoords{90}}{0.11}      %
      \curl{-30}{-724}{\tdplotsetthetaplanecoords{0}}{0.095}      %
      \curlf{-79}{-132}{\tdplotsetthetaplanecoords{90}}{0.095}    %
    \end{scope}
    \draw[rotc,->] ([shift=(-26.6:130)]721,-996.5)
      arc[start angle=-26.6,end angle=2.8,radius=130];
    \draw[rotc] (280,-1018) -- (277,-978) -- (237,-980);
    \draw[rotc,->] ([shift=(-26.57:500)]221,-754) arc[start angle=-26.57,end angle=-16.59,radius=500];
    \draw[rotc,->] ([shift=(-26.57:380)]221,-754) arc[start angle=-26.57,end angle=15.57,radius=380];
    \draw[rotc,->] ([shift=(-26.57:260)]221,-754) arc[start angle=-26.57,end angle=40.76,radius=260];
    \node[lab,rotate=0] at (723,-953) {$\epsilon^{(1)}_t$};
    \node[lab,rotate=0] at (649,-795) {$\epsilon^{(2)}_t$};
    \node[lab,rotate=0] at (529,-716) {$\epsilon^{(3)}_t$};
    \node[lab,rotate=0] at (300,65) {$\phi_t,\dot\phi_t$};
    \node[lab,rotate=0] at (-520,-855) {$O$};
    \node[lab,rotate=30] at (-211,-567) {$[{}^{O}x_t,{}^{O}y_t,{}^{O}z_t]^\top$};
    \node[lab,rotate=-5] at (855,-410) {$[{}^{B}\dot x_t,{}^{B}\dot y_t,{}^{B}\dot z_t]^\top$};
    \node[lab,rotate=26] at (-140,-725) {$\alpha_t,\dot\alpha_t$};
    \node[lab,rotate=-30] at (-150,-45) {$\beta_t,\dot\beta_t$};
    \node[lab,rotate=30] at (600,-139) {$\psi_t,\dot\psi_t$};
    \node[lab,rotate=0] at (160,-395) {$B$};
    \node[lab,rotate=15] at (200,-885) {$d_t$};
    \node[lab,rotate=-15] at (895,-892) {$e^{(1)}_t$};
    \node[lab,rotate=15] at (1207,-440) {$e^{(2)}_t$};
    \node[lab,rotate=40] at (1104,90) {$e^{(3)}_t$};
    \node[lab,rotate=-25] at (665,-503) {$\theta_t,\dot\theta_t$};
    \node[lab,rotate=-25] at (899,-1033) {$\chi_t$};
  \end{tikzpicture}}
  \caption{Mini Wheelbot coordinate frames and generalized coordinates. The
    world frame $O$, the body frame $B$, and the polar coordinates
    $(e^{(i)}_t,\epsilon^{(i)}_t)$ of the upcoming track center points are overlaid for reference.}
  \label{fig:wheelbot}
\end{figure}

\subsection{The Platform}
The Mini Wheelbot is a compact, underactuated, and dynamically unstable balancing robot~\cite{hose_mini_2025}.
It resembles a unicycle with a balancing reaction wheel (Fig.~\ref{fig:wheelbot}).
The arrangement of its wheels makes the yaw dynamics highly nonlinear, requiring long-horizon planning for control~\cite{hose_mini_2025}.
Its small size leads to fast dynamics that are highly sensitive to ground contact and gyroscopic effects, which are difficult to model.
The robot is actuated by two powerful motors, torque-controlled at $167~\mathrm{Hz}$, enabling aggressive maneuvers.
\subsection{Challenging Long-Horizon Racing}
We use the standard RL formulation~\cite{frauenknecht_rollouts_2025}, in which a policy $\pi(a_t | s_t)$ interacts with an environment with unknown dynamics $p(s_{t+1} | s_t, a_t)$ and reward $r(s_t, a_t)$.
For the Mini Wheelbot racing task, the state $s_t \in \mathbb{R}^{78}$ is defined as
\begin{equation}
\begin{aligned}
s_t = [&\phi_t,\ \theta_t,\ \psi_t,\ \alpha_t,\ \beta_t,\ {}^{O}x_t,\ {}^{O}y_t,\ {}^{O}z_t, \\
&\dot{\phi}_t,\ \dot{\theta}_t,\ \dot{\psi}_t,\ \dot{\alpha}_t,\ \dot{\beta}_t,\ {}^{B}\dot{x}_t,\ {}^{B}\dot{y}_t,\ {}^{B}\dot{z}_t, \\
&d_t,\ \chi_t, \ e^{(1)}_t,\ \dots,\ e^{(30)}_t,\ \epsilon^{(1)}_t,\ \dots,\ \epsilon^{(30)}_t]\Tr.
\end{aligned}
\end{equation}
Here, $\phi_t$, $\theta_t$, and $\psi_t$ are the yaw-roll-pitch Euler angles of the robot body, while $\alpha_t$ and $\beta_t$ are the driving and reaction wheel angles.
The body center position in the world frame $O$ is $[{}^{O}x_t, {}^{O}y_t, {}^{O}z_t]\Tr$, and its linear velocities in the body frame $B$ are $[{}^{B}\dot{x}_t, {}^{B}\dot{y}_t, {}^{B}\dot{z}_t]\Tr$.
The cross-track error $d_t$ gives the lateral deviation from the track centerline, and the course-angle error $\chi_t$ gives the heading misalignment with the track.
The pairs $(e^{(i)}_t, \epsilon^{(i)}_t)$ are the polar coordinates of the $i$-th upcoming track center point in the robot’s local frame, as seen in Fig.~\ref{fig:wheelbot}.

The action $a_t$ gives torque commands to the driving and reaction wheels, i.e.,\ $a_t = [\tau^\alpha_t, \tau^\beta_t]\Tr$.
The total torque applied to the motors is $a_t + \tau^{\mathrm{bal}}_t$, where $\tau^{\mathrm{bal}}_t$ is a linear pre-stabilizing control input as in~\cite{hose_mini_2025}.
Importantly, the RL agent’s torque authority is large enough to fully override this pre-stabilizing controller, leading to crashes early in training.

The reward is defined as
\begin{equation}
\begin{aligned}
r(s_t, a_t) = & 10 \cdot v(s_t)
+ 2.5 \cdot \Big(1 - \tfrac{|d_t|}{W/2}\Big) \\
& + 2.5 \cdot \Big(1 - \tfrac{|\chi_t|}{\pi/2}\Big)
- 200 \cdot \mathds{1}_{\mathrm{fail}}(s_t),
\end{aligned}
\end{equation}
where $v(s_t)$ is the robot’s velocity projected onto the track centerline, $W$~is the track width, and $\mathds{1}_{\mathrm{fail}}(s_t)$ is $1$ if the robot fails by flipping over or leaving the track, and $0$ otherwise.

To negotiate a corner (Fig.~\ref{fig:teaser}, right), the agent needs a favorable exit from the previous corner.
This requires planning over several hundred control steps, much longer than in typical MBRL benchmarks with rollouts under 50 steps~\cite{frauenknecht_rollouts_2025}.
Together, the difficult-to-model dynamics and long-horizon planning make this task a demanding test for real-world MBRL.
\section{Real-World MBRL for Generalizable Racing}
We now describe our approach to learning aggressive, generalizable racing policies directly from hardware.
After a primer on Infoprop Dyna (prior work), we present our data augmentation scheme and treatment of partial observability.
\subsection{A Primer on Infoprop Dyna}
\label{sec:long_horizon}
Infoprop Dyna generates long-horizon rollouts that better reflect true trajectories while measuring model-induced corruption~\cite{frauenknecht_rollouts_2025}.
It uses the Dyna-style MBRL setting~\cite{sutton_dyna_1991} as shown in Fig.~\ref{fig:teaser}, in which a learned dynamics model $\hat{p}(s_{t+1} | s_t, a_t)$ generates rollouts that branch from real-world states and augment real data for policy improvement~\cite{janner_when_2019}.
A probabilistic ensemble~\cite{lakshminarayanan_simple_2017, chua_deep_2018} is used as the dynamics model.
It comprises a set of $E$ neural networks $\{\hat{p}_e\}_{e=1}^E$, each trained on a bootstrapped version of the dataset $\mathcal{D}$.
The predictive distribution of ensemble member $e$ is given by
\begin{equation}
    \hat{p}_e(s_{t+1} | s_t, a_t) = \mathcal{N}(s_{t+1} | \mu_{e}(s_t, a_t),\, \Sigma_{e}(s_t, a_t)).
\end{equation}
The individual variances capture \emph{aleatoric} uncertainty from environmental stochasticity, while disagreement among members captures \emph{epistemic} uncertainty, which vanishes with sufficient data.
A prediction is sampled by drawing a member $e' \sim \mathrm{Uniform}\{1,\ldots,E\}$ and then $\hat{s}_{t+1} \sim \hat{p}_{e'}(\cdot | s_t, a_t)$.
This combines epistemic and aleatoric uncertainty into a single predictive distribution, which can distort the data distribution when propagated over long horizons~\cite[Fig.~1]{frauenknecht_rollouts_2025}.
Infoprop reinterprets each sample $\hat{s}_{t+1}$ as a \emph{noisy observation} of a ground-truth state $s_{t+1}$.
Concretely, Infoprop assumes that
\begin{equation}
    \hat{s}_{t+1} | {s}_{t+1} \;\sim\; \mathcal{N}\!\left({s}_{t+1},\; {\Sigma}_{t+1}^{\mathrm{epist}}\right),
    \label{eq:obs_model}
\end{equation}
where ${\Sigma}_{t+1}^{\mathrm{epist}}$ is the observation noise covariance representing epistemic uncertainty. %
Infoprop then asks how much information we lose about the ground truth $s_{t+1}$ by relying on the prediction $\hat{s}_{t+1}$.
This is the conditional entropy $\mathbb{H}(s_{t+1} | \hat{s}_{t+1})$.

In practice, Infoprop uses the ensemble to construct a Gaussian proxy $\mathcal{N}(\bar \mu_{t+1}, \bar \Sigma_{t+1})$ for the distribution of $s_{t+1}$ and approximates ${\Sigma}_{t+1}^{\mathrm{epist}}$ from finite samples.
The conditional distribution of $s_{t+1}$ given $\hat{s}_{t+1}$ is then computed via a Kalman update, and its entropy $\mathbb{H}(s_{t+1} | \hat{s}_{t+1})$ serves as the per-step information-loss signal~\cite{frauenknecht_rollouts_2025}.
To continue the rollout, the next state is sampled from the estimated ground-truth distribution, which contains only aleatoric uncertainty with the epistemic uncertainty \emph{filtered} out, thus yielding more realistic rollouts.
At the same time, the cumulative information loss over a rollout represents the accumulation of model-induced corruption.
This is depicted in Fig.~\ref{fig:teaser} (left) as fading model rollouts.
Infoprop truncates a rollout once the per-step or cumulative information loss exceeds its threshold,
\begin{equation}
    \mathbb{H}(s_{t+1} | \hat{s}_{t+1}) > \lambda_1 \quad \text{or} \quad \textstyle\sum_{k=0}^{t} \mathbb{H}(s_{k+1} | \hat{s}_{k+1}) > \lambda_2,
    \label{eq:infoprop_thresholds}
\end{equation}
where $\lambda_1$ and $\lambda_2$ are the per-step and cumulative information-loss thresholds, respectively.
Following~\cite{frauenknecht_rollouts_2025}, both thresholds are derived from the per-step information-loss statistics of the training buffer rather than tuned by hand.
Specifically, we set $\lambda_1$ to the maximum per-step information loss in the training data.
A larger $\lambda_1$ would admit steps less accurate than any in the observed data, whereas a smaller one would truncate rollouts once they leave well-covered states.
We use a maximum rollout length of 1000 steps and accordingly set $\lambda_2$ to 1000 times the first percentile of these per-step losses.
A larger $\lambda_2$ would trade more accumulated model error for longer rollouts, and a smaller one the reverse.
Since both thresholds are recomputed from the growing buffer in every round, they adapt to the improving model.
\subsection{Model-Based Data Augmentation}
\label{sec:invariances}
Data collection for real-world RL is usually done in controlled and limited settings, which restricts the generalization of the agent.
Even with reliable long-horizon rollouts, the conventional branched rollout procedure~\cite{janner_when_2019} can only generate synthetic experience close to the collected data.
We address this data bottleneck by exploiting dynamics and task structure.

An RL state space can often be split into physics and task-specific dimensions, i.e., $s_t = [\sphys_t, \stask_t]\Tr$.
The task-specific component is often a known function of the physics state together with a known task context $c$, i.e.,
\begin{equation}
    \stask_t = g(\sphys_t,\, c).
\end{equation}
Hence, we can focus on the dynamics over $\sphys_t$ and deterministically construct $\stask_t$ at each step.
For Mini Wheelbot racing, the task-specific component gives the agent information about the relative track position, i.e.,
\begin{equation}
    \stask_t = [d_t,\ \chi_t,\ e^{(1)}_t,\ \dots,\ e^{(30)}_t,\ \epsilon^{(1)}_t,\ \dots,\ \epsilon^{(30)}_t]\Tr,
\end{equation}
and the remaining dimensions form the physics state $\sphys_t$.
The track layout represents the task context $c$.

We can further divide $\sphys_t$ into variant components $\sV_t$ and invariant components $\sI_t$, which are characterized by a set of transformations $\mathcal{T}$ acting on $\sI_t$ such that for all $T \in \mathcal{T}$,
\begin{equation}
\begin{aligned}
    &p\!\left([\sV_{t+1},T(\sI_{t+1})]\Tr | [\sV_t,T(\sI_t)]\Tr, a_t\right) \\
    &\qquad =  p\!\left([\sV_{t+1},\sI_{t+1}]\Tr | [\sV_t,\sI_t]\Tr, a_t\right).
\end{aligned}
    \label{eq:invariance}
\end{equation}
The physics of the Mini Wheelbot is invariant to planar rigid-body motions, i.e., translations and rotations of the XY-position $[{}^{O}x_t, {}^{O}y_t]\Tr$ together with yaw $\phi_t$, and to shifts in the absolute wheel angles $[\alpha_t, \beta_t]\Tr$; these form the invariant state $\sI_t$.
The remaining components form the variant state $\sV_t$.

We can exploit this structure by learning a dynamics model over $\sV_t$ alone, while propagating $\sI_t$ via known maps of the form $\sI_{t+1} = f(\sI_t, \sV_t, \sV_{t+1})$.
For the Mini Wheelbot, $f$ integrates the yaw and wheel angles from their rates, and the global XY-position from body-frame velocities rotated into the world frame.
Since $\sI_t$ is not an input to the model, transforming it by any $T \in \mathcal{T}$ while holding $\sV_t$ fixed leaves every model query unchanged, consistent with \eqref{eq:invariance}.
We can further randomize the task context $c$ to synthesize scenarios absent from the collected data.
Hence, we initialize each model rollout with a variant state $\sV_{0}$ that the model has seen, combined with a transformed invariant state and a randomized task context.
This lets us turn data collected in limited settings into a much wider range of scenarios, including ones more challenging and informative than any in the real-world dataset, as seen in Fig.~\ref{fig:teaser} (left).
This decomposition only requires dynamics invariances and a task state computable from a known context, typical of many mobile robots on flat ground.

\subsection{Handling Partial Observability}
\label{sec:partial_observability}
The MBRL framework discussed thus far assumes fully observed, memoryless states, an assumption that rarely holds in practice.
On the real Mini Wheelbot, the variant state $\sV_t$ is not directly observable and is instead reconstructed by an onboard state estimator~\cite{hose_mini_2025}.
The resulting estimate is affected by sensor noise, filtering lag, estimator bias, and wheel slip, making the learning problem partially observable.
We address this by conditioning the dynamics model on a short history of $H=20$ estimated variant states and actions~\cite{Hwangbo2019}:
\begin{equation}
    \hat{s}^{\mathrm{V}}_{t+1} \sim \hat{p}(\cdot | \sV_{t-H+1:t}, a_{t-H+1:t}).
\end{equation}
With $\sV_t \in \mathbb{R}^{11}$ and $a_t \in \mathbb{R}^{2}$, the model thus maps a 260-dimensional input to the 11-dimensional next variant state.
The model is trained to predict the next variant state as reconstructed by the estimator, so it implicitly learns the joint dynamics of the physical system and the estimator.
This avoids the need for an explicit observation model or belief-state representation while remaining compatible with the Infoprop rollout and truncation mechanisms in Section~\ref{sec:long_horizon}.
\section{Implementation and Experimental Setup}
\label{sec:experimental_setup}
We now describe our parallel implementation, tracks, baseline, data collection protocol, and training configuration.
\subsection{Adopting Large-Scale Parallelism for Real-World MBRL}
\label{sec:parallel}
We adopt large-scale parallel data generation and training, a common practice in sim-to-real RL~\cite{rudin_learning_2022, tang_deep_2024}, to reduce training time.
This fits naturally with our data augmentation scheme, which turns limited real-world data into a large, diverse pool of imagined task scenarios to parallelize over.
To this end, we develop Infoprop-JAX, a JAX-based~\cite{jax2018github} version of Infoprop Dyna built on top of Brax~\cite{freeman_brax_2021}, a framework designed for large-scale parallel simulation.
We replace the conventional physics simulator with a highly scalable Infoprop pipeline that handles vectorized ensemble model inference, information-loss tracking, variable-length rollout truncation, and history-conditioned rollouts.
This allows us to retrain and redeploy the agent within minutes, resulting in short idle time between data collection rounds.
Our implementation is fully open source, with extensive documentation and a generic hardware interface that lets others adapt it to their own robot learning applications.

\subsection{Track Configurations}
Each track is a closed circuit that fits within a $2~\mathrm{m} \times 2~\mathrm{m}$ arena, which suffices for the compact Mini Wheelbot (height of $13.4~\mathrm{cm}$).
All real-world training data is collected on a single track, shown in Fig.~\ref{fig:train_evolution_panel}.
During model-based training, the agent imagines racing on diverse track layouts via the task context randomization of Section~\ref{sec:invariances}.
We use 200 track configurations varying in curvature, shape, size, and travel direction (clockwise or counterclockwise).
They are generated by perturbing the convex hull of 10 to 20 randomly sampled waypoints and smoothing it.
The resulting layouts have centerline lengths of $3.6$--$5.9~\mathrm{m}$, a constant width $W = 0.3~\mathrm{m}$, and tightest centerline corner radii of roughly $0.1$--$0.3~\mathrm{m}$.

\subsection{Baseline Controller}
\label{sec:baseline_ampc}
We use the same approximate MPC (AMPC) as in the original Mini Wheelbot work~\cite{hose_mini_2025}.
It imitates a nonlinear MPC that tracks yaw and driving-wheel setpoints under torque bounds, without explicit constraints on velocity or yaw rate.
These setpoints are provided by an experienced human operator via a joystick interface~\cite{menn_preferential_2026}.
The AMPC follows the sim-to-real paradigm, and prior to this work it was the only controller for driving the Mini Wheelbot.
Hence, we use it to warm-start the training process and to serve as a reference for the existing control stack, while Section~\ref{sec:comparison} compares against learning-based baselines.
\subsection{Data Collection Protocol}
\label{sec:protocol}
The real-world dataset is warm-started with one minute (10\,000 transitions) of trajectories collected by manually driving the robot around the track using the joystick-driven AMPC~\cite{hose_mini_2025}.
From the second round onward, data is collected by executing the current learned policy on the robot for one minute per round.
After each round, the dynamics model ensemble is retrained on the full dataset, followed by model-based data generation and policy training.
This collect-train-deploy cycle is repeated until the agent's performance converges, as summarized in Fig.~\ref{fig:teaser} (left).
\subsection{Training Configuration}
\label{sec:training_config}
The dynamics model is an eight-member ensemble ($E=8$) of fully connected neural networks with five hidden layers of 512 neurons each, trained with a negative log-likelihood loss and early stopping.\footnote{All hyperparameters can be found in the Infoprop-JAX repository.}
Model learning is followed by ten epochs of agent training.
Each epoch draws 10\,000 initial states via the augmentation procedure of Section~\ref{sec:invariances} and launches 1000-step parallel rollouts from each.
Rollouts truncated by Infoprop or episode termination are re-initialized and continued for the remainder of the 1000 steps.
Each epoch then concludes with 10\,000 policy updates, each with a batch size of 1024.
We use Soft Actor-Critic (SAC)~\cite{haarnoja_soft_2018} as the policy optimizer.
Both the actor and the critic are fully connected neural networks with four hidden layers of 256 neurons each.
Across the ten epochs, this generates 100 million model-based transitions and applies 100\,000 policy updates per round, taking roughly two minutes on a single NVIDIA H100 graphics processing unit.

\section{Results}
\label{sec:results}
We now describe the training progress of the racing agent, evaluate its performance on tracks of increasing difficulty (Fig.~\ref{fig:performance_panel}), and compare it with baselines and ablations.
Videos are available at \url{https://youtu.be/LsabbQTep-8}.
\subsection{Learning to Race From Nine Minutes of Interaction}
\begin{figure}[!t]
    \centering
    \includegraphics[width=0.85\linewidth]{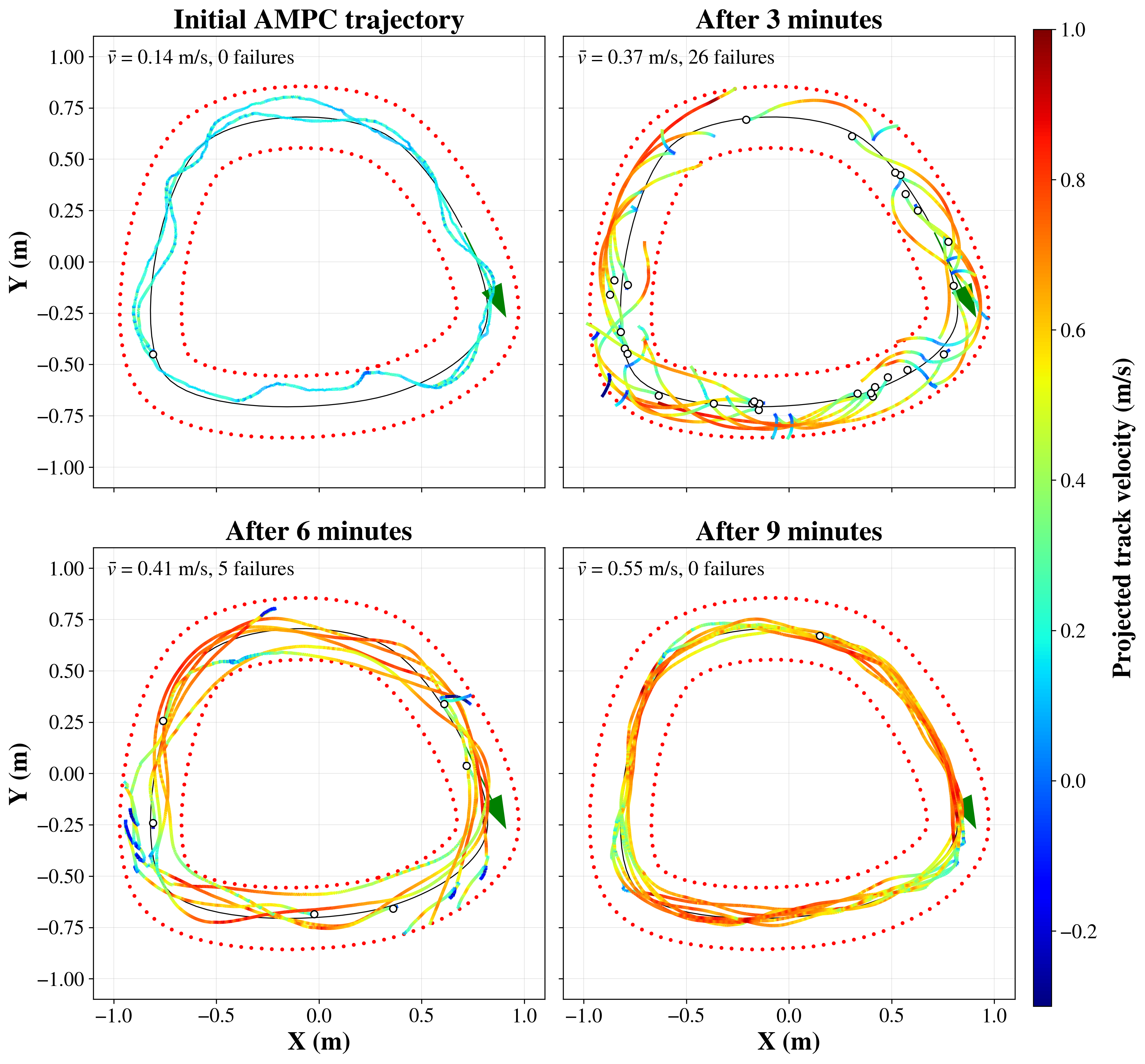}
    \caption{Training progress over nine minutes. The upper-left panel shows the joystick-driven AMPC trajectory used to warm-start the real-world dataset. The remaining panels show the agent after three, six, and nine minutes. Trajectories are color-coded by projected track velocity, with the arrow indicating the direction of travel. Circles mark trajectory starts. The black line traces the track centerline, and the red dots mark the track limits. Each panel reports the average velocity and the number of failures during that minute.}
    \label{fig:train_evolution_panel}
\end{figure}
\begin{figure*}[!t]
    \centering
    \includegraphics[width=0.90\linewidth]{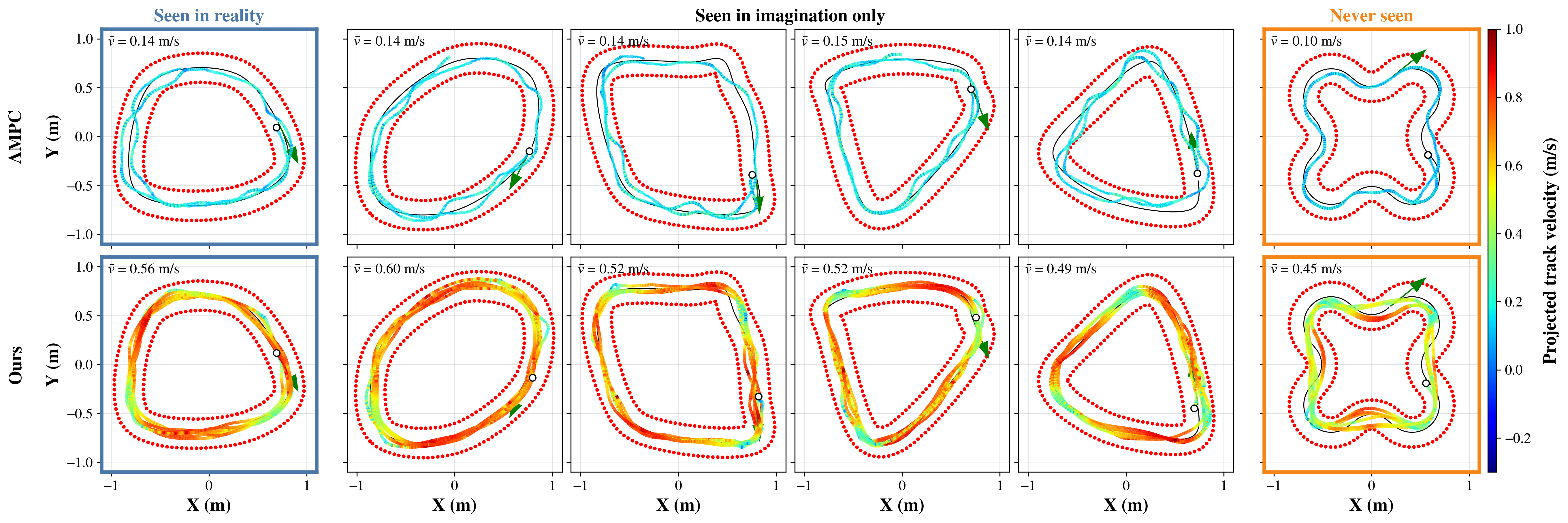}
    \caption{Trained agent (bottom) and joystick-driven AMPC (top) on six tracks, grouped by how the agent experienced them: the real-world training track (left), tracks seen only in imagination (middle), and a manually created track never seen in reality or imagination (right). Colors and markers are as in Fig.~\ref{fig:train_evolution_panel}.}
    \label{fig:performance_panel}
\end{figure*}
Fig.~\ref{fig:train_evolution_panel} shows how the agent's performance on the training track evolves.
Early on, failures are frequent, as reflected by the short trajectories and 26 failures at the three-minute mark.
Failures arise from leaving the track or crashing after overpowering the pre-stabilizing controller.
Over the next few minutes, the agent stays on track longer, with failures rarer by six minutes.
By nine minutes, the policy has converged to stable behavior, completing multiple laps without intervention.

\begin{figure}[!t]
    \centering
    \includegraphics[width=\linewidth]{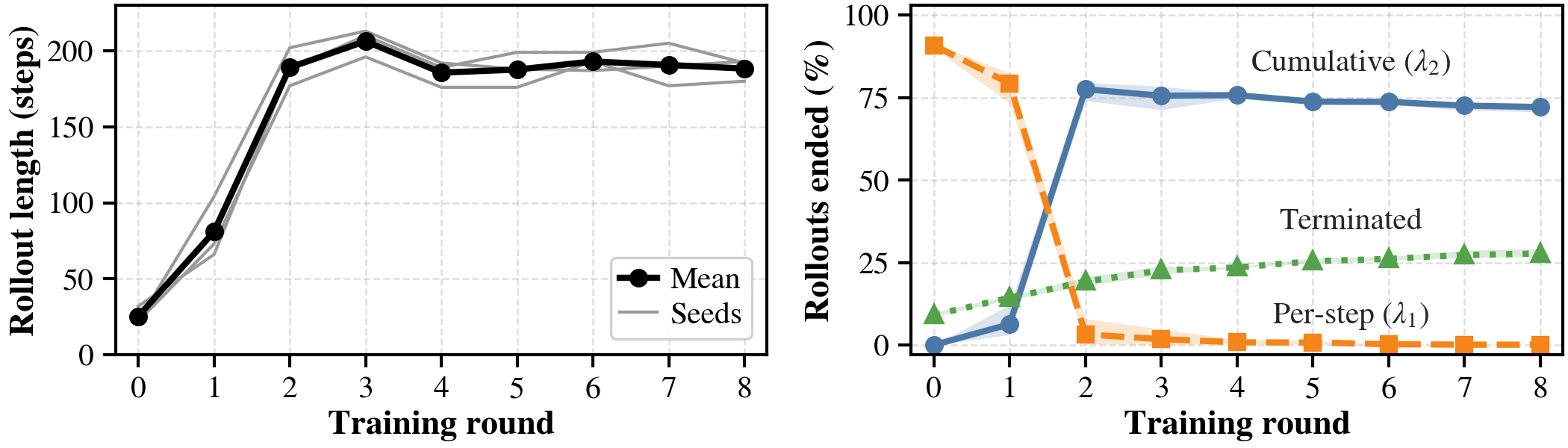}
    \caption{Model rollouts over the training rounds. Left: rollout length (mean and individual seeds). Right: percentage of rollouts ended by the cumulative ($\lambda_2$) or per-step ($\lambda_1$) information-loss threshold, or by termination (mean and range over three seeds). Round~$k$ uses $k{+}1$ minutes of real-world data.}
    \label{fig:rollout_truncation}
\end{figure}

Model rollouts grow longer early in training, from an average of 25 steps to around 190 steps by round~2, after which they plateau (Fig.~\ref{fig:rollout_truncation}, left).
Initially, the model has only seen a small region of the state-action space, so rollouts are cut short when they leave the region where the model is sufficiently accurate.
This is reflected in Fig.~\ref{fig:rollout_truncation} (right), where most early rollouts are truncated by the per-step threshold ($\lambda_1$).
As the agent stays on track longer, the model sees a wider state-action distribution, permitting longer rollouts.
Correspondingly, the share truncated by $\lambda_1$ decreases, while the share truncated by the cumulative information-loss threshold ($\lambda_2$) increases.
With longer rollouts, those initialized near failure states are terminated more often, as seen in the gradual rise in the share of terminated rollouts.
From round~2 on, rollouts thus end mainly due to accumulated rather than single-step model error.

\begin{figure}[!t]
    \centering
    \includegraphics[width=\linewidth]{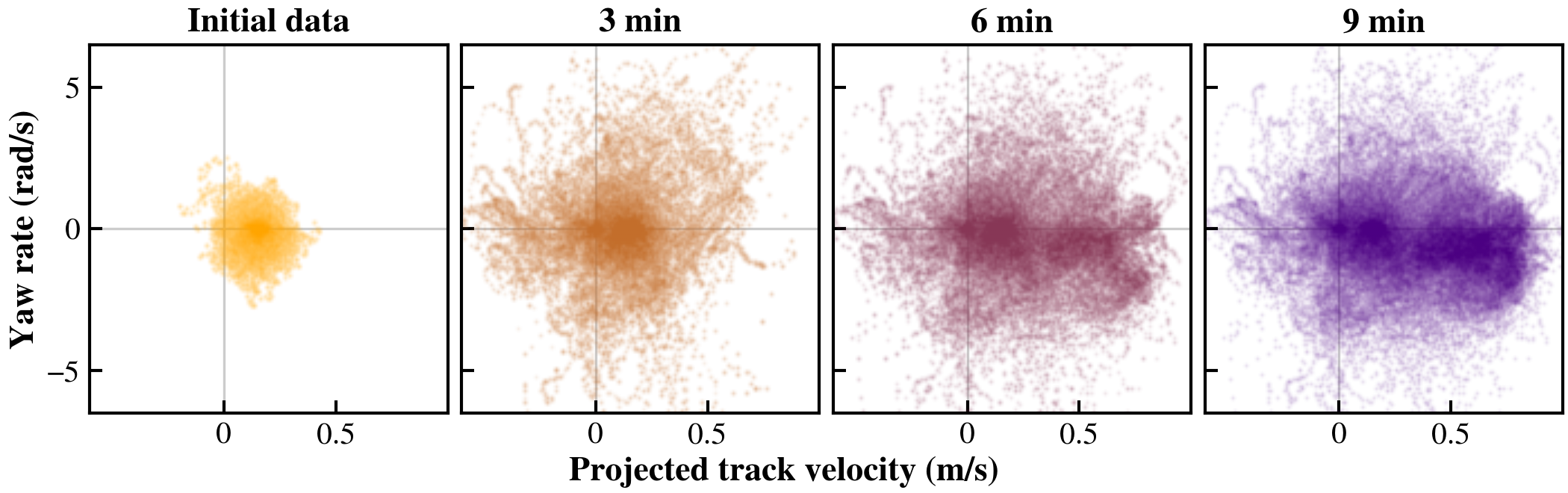}
    \caption{Joint distribution of projected track velocity (x-axis) and yaw rate (y-axis) as training progresses. The initial dataset (left) is concentrated around low velocities and yaw rates, reflecting the cautious behavior of the AMPC.}
    \label{fig:evolution_panel}
\end{figure}
Over the same period, the state distribution shown in Fig.~\ref{fig:evolution_panel} expands from the cautious low-velocity, low-yaw-rate behavior of the initial dataset to include higher velocities and more aggressive yaw rates.
All of this data is collected on a single track.
In the next subsection, we test whether this learned behavior generalizes beyond it.
\subsection{Generalizing to Tracks Not Seen on Hardware}
Across all tracks in Fig.~\ref{fig:performance_panel}, the trained agent's average velocity exceeds three times that of the joystick-driven AMPC.
The AMPC, driven by the operator at a steady pace that reliably avoids crashes, maintains a roughly constant velocity.
The trained agent instead accelerates aggressively on straights and decelerates near corners.

\begin{figure}[!t]
    \centering
    \includegraphics[width=\linewidth]{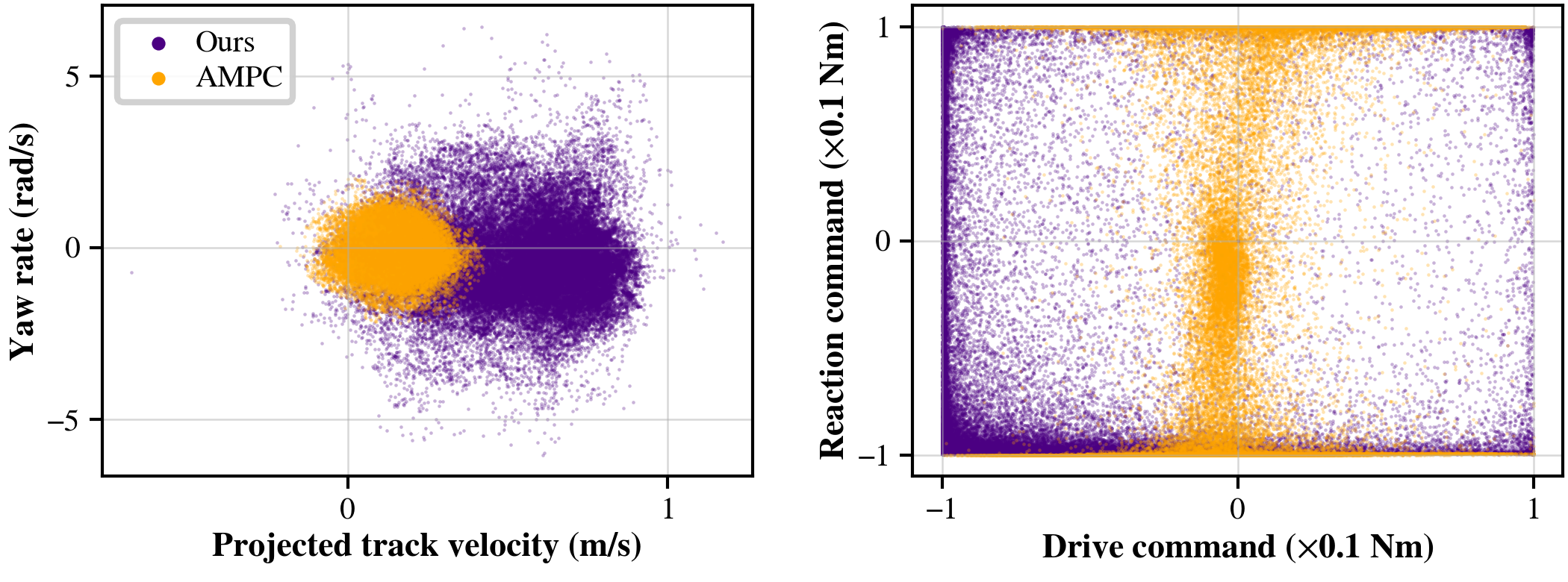}
    \caption{Comparison between the trained agent and the AMPC baseline, aggregated across all tracks. Left: joint distribution of projected track velocity (x-axis) and yaw rate (y-axis). Right: joint distribution of drive torque (x-axis) and reaction torque (y-axis) commands.}
    \label{fig:scatter_plots}
\end{figure}

The trained agent (Fig.~\ref{fig:scatter_plots}, left) achieves higher velocities than the AMPC while exhibiting a wider range of yaw rates, indicating more aggressive cornering.
Its yaw-rate magnitudes reach around three times the maximum observed for the AMPC at its operating point.
The drive torque commands (Fig.~\ref{fig:scatter_plots}, right) are much more aggressive than those of the AMPC, while both often saturate the reaction torque.
These plots indicate that the trained agent pushes the limits of the system much more than the AMPC, whose setpoint-tracking design does not explicitly target them.

We next examine the agent's performance on the triangular track (fifth column of Fig.~\ref{fig:performance_panel}).
During data collection, the agent experienced only the training track (leftmost column), which is clockwise with smooth right-hand turns.
The triangular track features sharper left-hand turns, since it is counterclockwise.
Despite this distribution shift, the agent navigates it at a high average velocity, albeit lower than on most clockwise tracks.

We call smooth clockwise tracks such as the training track in-distribution (ID) with respect to the real-world data, and sharp counterclockwise tracks such as the triangular track out-of-distribution (OOD).
This generalization rests on two ingredients.
First, even though the model's training data was collected only on the simple clockwise track, it contains left-hand correction maneuvers that the agent made to stay on track.
This can be seen from Fig.~\ref{fig:evolution_panel}, which shows positive yaw rates (indicating left-hand turns) at high velocities in the training data.
The model is hence capable of imagining left-hand turns, although to a lesser extent than right-hand turns, since the training data is biased toward the latter.
Second, the task context randomization of Section~\ref{sec:invariances} exposes the policy to counterclockwise tracks in imagination, letting it exploit this modeling capability to practice racing through left-hand turns before ever encountering such a track in the real world.

\begin{figure}[!t]
    \centering
    \includegraphics[width=0.85\linewidth]{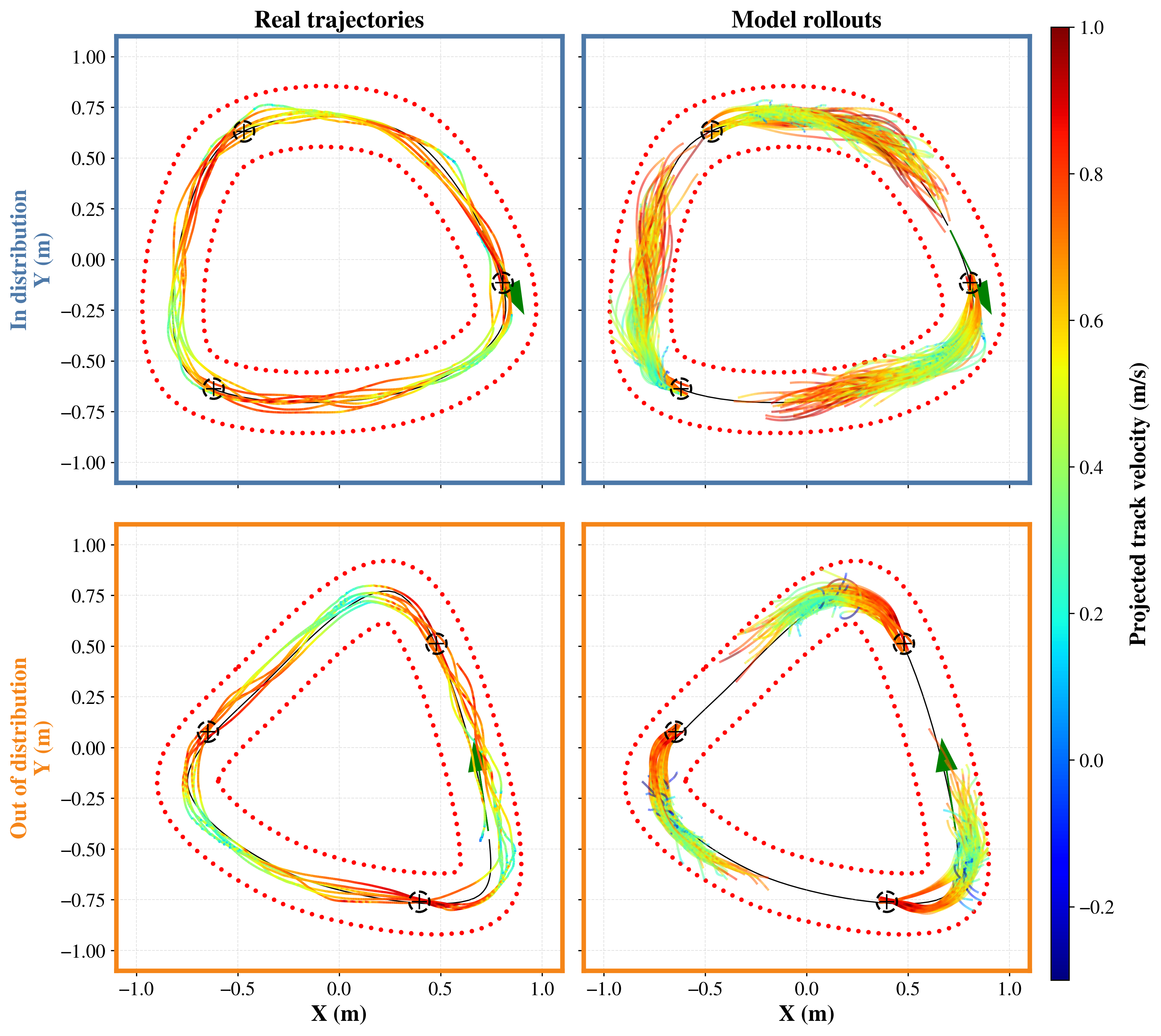}
    \caption{Real trajectories of the trained agent compared with model rollouts on the ID training track (top) and the OOD triangular track (bottom). Initial states are sampled from the circular regions on each track, and the model rollouts are truncated by the Infoprop criterion.}
    \label{fig:performance_panel_rollouts}
\end{figure}

\begin{figure}[!t]
    \centering
    \includegraphics[width=0.85\linewidth]{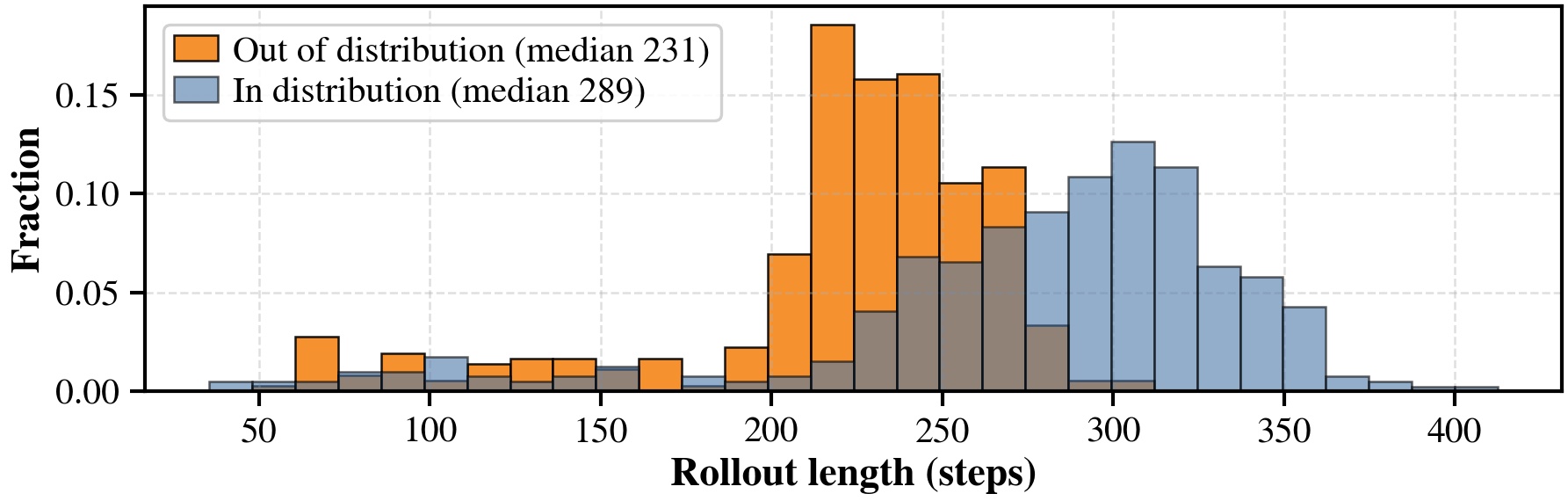}
    \caption{Distribution of model rollout lengths on the ID training track (blue) and the OOD triangular track (orange). Rollouts start from the regions in Fig.~\ref{fig:performance_panel_rollouts}. Infoprop shortens rollouts where the model is less accurate.}
    \label{fig:rollout_length_hist}
\end{figure}

On both tracks in Fig.~\ref{fig:performance_panel_rollouts}, model rollouts closely match real trajectories in path and projected track velocity.
This qualitatively validates the Infoprop rollout scheme.
Rollouts are longer on the ID training track than on the OOD triangular track (Fig.~\ref{fig:rollout_length_hist}), as expected: the model is more accurate where it was trained, so Infoprop permits longer rollouts there.

To further test generalization, we manually created a track with alternating sharp left and right turns (rightmost column of Fig.~\ref{fig:performance_panel}).
Since it is not among the 200 randomized tracks, the agent never saw it in reality or imagination.
The agent still races this track, albeit at a lower average velocity than on the other tracks.
This suggests broader generalization beyond the training setup, rather than memorization of the track pool.

\subsection{Comparison With Baselines and Ablations}
\label{sec:comparison}

\begin{table}[!t]
\centering
\caption{Comparison With Baselines and Ablations}
\label{tab:comparison}
\footnotesize\setlength{\tabcolsep}{3pt}
\begin{tabularx}{\columnwidth}{c >{\raggedright\arraybackslash}X *{3}{>{\centering\arraybackslash}X}}
\toprule
 & Method & Return ($\times 10^3$) & Lap time (s) & \mbox{Crashes/min} \\
\midrule
\multirow{5}{*}{\rotatebox{90}{ID}} & Ours          & $\bm{100.7 \pm 1.2}$ & $\bm{7.9 \pm 0.2}$ & $\bm{0}$ \\
 & MBPO-1000     & $9.5 \pm 14.5$  & $14.4^{a}$ & $25.3 \pm 20.2$ \\
 & MBPO-200      & $94.1 \pm 1.7$  & $9.1 \pm 0.4$    & $\bm{0}$ \\
 & SAC           & $5.8 \pm 1.5$   & --               & $7.7 \pm 2.1$ \\
 & Ours w/o aug. & $93.0 \pm 1.2$  & $8.2 \pm 0.4$    & $\bm{0}$ \\
\midrule
\multirow{5}{*}{\rotatebox{90}{OOD}} & Ours          & $\bm{98.6 \pm 1.7}$  & $\bm{8.0 \pm 0.2}$ & $\bm{0}$ \\
 & MBPO-1000     & $6.5 \pm 9.6$   & $9.3^{a}$  & $27.7 \pm 20.5$ \\
 & MBPO-200      & $94.3 \pm 1.3$  & $9.0 \pm 0.2$    & $\bm{0}$ \\
 & SAC           & $1.6 \pm 0.4$   & --               & $26.0 \pm 2.0$ \\
 & Ours w/o aug. & $7.8 \pm 0.8$   & $10.8 \pm 2.2$   & $8.7 \pm 1.5$ \\
\bottomrule
\end{tabularx}
\\[2pt]
\begin{minipage}{\columnwidth}
\scriptsize Mean $\pm$ standard deviation over three seeds; best values in bold. Return is the average episode return over one minute of driving, excluding resets. Ours w/o aug.\ is our approach without data augmentation. $^{a}$Only one seed completed at least one lap.
\end{minipage}
\end{table}

We compare our approach with Model-Based Policy Optimization (MBPO)~\cite{janner_when_2019} and SAC, as well as an ablation without data augmentation.
For MBPO, we use fixed rollout lengths of 1000 steps (\mbox{MBPO-1000}) and 200 steps (\mbox{MBPO-200}). These are the maximum for Infoprop and the plateau of its rollouts (Fig.~\ref{fig:rollout_truncation}), respectively.
For SAC, we use layer normalization and an update-to-data ratio of 20, similar to Smith et al.~\cite{smith_walk_2022}.
Each method is trained with three seeds on hardware, using nine minutes of interaction from the same initial dataset.
Each policy is evaluated for one minute on the ID training track and the OOD triangular track (Table~\ref{tab:comparison}).

Our approach outperforms all baselines and ablations on both tracks, achieving the highest return, fastest lap time, and zero crashes.
MBPO-1000 shares all components of our approach except Infoprop, which is replaced by a fixed rollout length of 1000 steps.
Only one of its three seeds completes a lap, albeit unreliably, while the other two crash frequently.
This shows the importance of uncertainty-aware rollouts, which prevent the model from being queried outside its region of reliability.
\mbox{MBPO-200} also avoids crashes, but its laps are slower than ours on both tracks, suggesting that MBPO can perform well with a properly tuned rollout length.
However, such tuning is prohibitively expensive on hardware.
Infoprop instead determines rollout lengths in a principled and automatic way from model uncertainty, making it more practical for real-world applications.
SAC achieves the lowest return and completes no lap on either track.
Finally, the ablation without data augmentation performs well on the ID track but fails to generalize to the OOD track, showing that data augmentation is key to generalizing from limited data.

\section{Limitations}
Our approach has three main limitations.
First, we currently do not consider safety during learning, allowing the agent to crash, especially in the initial stages of training.
Using the dynamics model to keep the agent within safe regions during learning is an important direction for future work.
Second, our history-based state representation may not capture all control-relevant dynamics.
One can tackle this using latent dynamics models~\cite{Wu2023Mar} that learn directly from a history of raw sensor and perception data, although principled uncertainty quantification for such models remains an open problem.
Finally, we relied on a few trials of manual hyperparameter tuning, finding the relative learning rates for the model and the policy, as well as the target entropy, to be especially influential for stable learning.
A systematic study of how model and agent learning interact is crucial for the wider adoption of MBRL.
\section{Conclusion}
To the best of our knowledge, we provide the first demonstration of MBRL learning generalizable, near-limit behaviors on a dynamically unstable platform solely from hardware interaction.
From nine minutes of interaction on a single track, our agent races at more than three times the average speed of a joystick-driven MPC and outperforms RL baselines.
Uncertainty-aware rollouts enable reliable long-horizon imagination, while data augmentation enables generalization to unseen tracks.
Our results show that with principled uncertainty quantification and careful state-space decomposition, MBRL can recover the key advantages of sim-to-real transfer without explicitly designing a physics simulator.
Hence, we position uncertainty-aware MBRL as a viable alternative to the sim-to-real paradigm.

\section*{Acknowledgment}
The authors thank Jakob K\"ompel and Sebastian Giedyk for help with the implementation and experiments, and Malavika Rajeev and Artur Eisele for feedback on the manuscript.
Claude (Anthropic) assisted with coding and with editing text.

\bibliographystyle{IEEEtran}
\bibliography{references}

@IEEEtranBSTCTL{IEEEexample:BSTcontrol,
  CTLuse_forced_etal = "yes",
  CTLmax_names_forced_etal = "6",
  CTLnames_show_etal = "1"
}

@article{kaufmann_champion-level_2023,
	title = {Champion-level drone racing using deep reinforcement learning},
	pages = {982--987},
	number = {7976},
	volume = {620},
	journal = {Nature},
	author = {Kaufmann, Elia and Bauersfeld, Leonard and Loquercio, Antonio and Müller, Matthias and Koltun, Vladlen and Scaramuzza, Davide},
	year = {2023},
}

@inproceedings{rudin_learning_2022,
	title = {Learning to walk in minutes using massively parallel deep reinforcement learning},
	pages = {91--100},
	booktitle = {Proc. Conf. Robot Learn. {(CoRL)}},
	author = {Rudin, Nikita and Hoeller, David and Reist, Philipp and Hutter, Marco},
	year = {2022},
}

@article{tang_deep_2024,
	title = {Deep reinforcement learning for robotics: {A} survey of real-world successes},
	pages = {153--188},
	volume = {8},
	journal = {Annu. Rev. Control Robot. Auton. Syst.},
	author = {Tang, Chen and Abbatematteo, Ben and Hu, Jiaheng and Chandra, Rohan and Martín-Martín, Roberto and Stone, Peter},
	year = {2025},
}

@inproceedings{smith_walk_2022,
	title = {Demonstrating a walk in the park: {L}earning to walk in 20 minutes with model-free reinforcement learning},
	booktitle = {Proc. Robot.: Sci. Syst. {(RSS)}},
	author = {Smith, Laura M. and Kostrikov, Ilya and Levine, S.},
	year = {2023},
}

@inproceedings{chua_deep_2018,
	title = {Deep reinforcement learning in a handful of trials using probabilistic dynamics models},
	booktitle = {Proc. Adv. Neural Inf. Process. Syst. {(NeurIPS)}},
	author = {Chua, Kurtland and Calandra, Roberto and McAllister, Rowan and Levine, Sergey},
	year = {2018},
}

@inproceedings{lakshminarayanan_simple_2017,
	title = {Simple and scalable predictive uncertainty estimation using deep ensembles},
	booktitle = {Proc. Adv. Neural Inf. Process. Syst. {(NeurIPS)}},
	author = {Lakshminarayanan, Balaji and Pritzel, Alexander and Blundell, Charles},
	year = {2017},
}

@inproceedings{frauenknecht_macura_2024,
	title = {Trust the model where it trusts itself -- {M}odel-based actor-critic with uncertainty-aware rollout adaption},
	pages = {13973--14005},
	booktitle = {Proc. Int. Conf. Mach. Learn. {(ICML)}},
	author = {Frauenknecht, Bernd and Eisele, Artur and Subhasish, Devdutt and Solowjow, Friedrich and Trimpe, Sebastian},
	year = {2024},
}

@inproceedings{frauenknecht_rollouts_2025,
	title = {On rollouts in model-based reinforcement learning},
	booktitle = {Proc. Int. Conf. Learn. Represent. {(ICLR)}},
	author = {Frauenknecht, Bernd and Subhasish, Devdutt and Solowjow, Friedrich and Trimpe, Sebastian},
	year = {2025},
}

@inproceedings{hose_mini_2025,
	title = {The {Mini Wheelbot}: {A} testbed for learning-based balancing, flips, and articulated driving},
	pages = {1339--1346},
	booktitle = {Proc. {IEEE} Int. Conf. Robot. Autom. {(ICRA)}},
	author = {Hose, Henrik and Weisgerber, Jan and Trimpe, Sebastian},
	year = {2025},
}

@inproceedings{Margolis2022May,
	author = {Margolis, Gabriel B. and Yang, Ge and Paigwar, Kartik and Chen, Tao and Agrawal, Pulkit},
	title = {Rapid locomotion via reinforcement learning},
	booktitle = {Proc. Robot.: Sci. Syst. {(RSS)}},
	year = {2022},
}

@inproceedings{Tan2018,
	author = {Tan, Jie and Zhang, Tingnan and Coumans, Erwin and Iscen, Atil and Bai, Yunfei and Hafner, Danijar and Bohez, Steven and Vanhoucke, Vincent},
	title = {Sim-to-real: {L}earning agile locomotion for quadruped robots},
	booktitle = {Proc. Robot.: Sci. Syst. {(RSS)}},
	year = {2018},
}

@article{Hwangbo2019,
	author = {Hwangbo, Jemin and Lee, Joonho and Dosovitskiy, Alexey and Bellicoso, Dario and Tsounis, Vassilios and Koltun, V. and Hutter, Marco},
	title = {Learning agile and dynamic motor skills for legged robots},
	number = {26},
	volume = {4},
	journal = {Sci. Robot.},
	year = {2019},
}

@inproceedings{Siekmann2020,
	author = {Siekmann, Jonah and Valluri, S. and Dao, Jeremy and Bermillo, Lorenzo and Duan, Helei and Fern, Alan and Hurst, J.},
	title = {Learning memory-based control for human-scale bipedal locomotion},
	booktitle = {Proc. Robot.: Sci. Syst. {(RSS)}},
	year = {2020},
}

@inproceedings{Kumar2021,
	author = {Kumar, Ashish and Fu, Zipeng and Pathak, Deepak and Malik, Jitendra},
	title = {{RMA}: {R}apid motor adaptation for legged robots},
	booktitle = {Proc. Robot.: Sci. Syst. {(RSS)}},
	year = {2021},
}

@inproceedings{Xie2020Nov,
	author = {Xie, Zhaoming and Da, Xingye and van de Panne, Michiel and Babich, Buck and Garg, Animesh},
	title = {Dynamics randomization revisited: {A} case study for quadrupedal locomotion},
	pages = {4955--4961},
	booktitle = {Proc. {IEEE} Int. Conf. Robot. Autom. {(ICRA)}},
	year = {2021},
}

@article{Radosavovic2023Mar,
	author = {Radosavovic, Ilija and Xiao, Tete and Zhang, Bike and Darrell, Trevor and Malik, Jitendra and Sreenath, Koushil},
	title = {Real-world humanoid locomotion with reinforcement learning},
	number = {89},
	volume = {9},
	journal = {Sci. Robot.},
	year = {2024},
}

@inproceedings{Ha2020,
	author = {Ha, Sehoon and Xu, P. and Tan, Zhenyu and Levine, S. and Tan, Jie},
	title = {Learning to walk in the real world with minimal human effort},
	pages = {1110--1120},
	booktitle = {Proc. Conf. Robot Learn. {(CoRL)}},
	year = {2021},
}

@article{Lambert2019,
  author={Lambert, Nathan O. and Drew, Daniel S. and Yaconelli, Joseph and Levine, Sergey and Calandra, Roberto and Pister, Kristofer S. J.},
  journal = {{IEEE} Robot. Autom. Lett.},
  title = {Low-level control of a quadrotor with deep model-based reinforcement learning},
  pages = {4224--4230},
  number = {4},
  volume = {4}, 
  year={2019},
}

@incollection{Wu2023Mar,
	author = {Wu, Philipp and Escontrela, Alejandro and Hafner, Danijar and Abbeel, Pieter and Goldberg, Ken},
	title = {{DayDreamer}: {W}orld models for physical robot learning},
	pages = {2226--2240},
	booktitle = {Proc. Conf. Robot Learn. {(CoRL)}},
	year = {2023},
}

@inproceedings{Bi2023,
	author = {Bi, Thomas and D'Andrea, Raffaello},
	title = {Sample-efficient learning to solve a real-world labyrinth game using data-augmented model-based reinforcement learning},
	pages = {7455--7460},
	booktitle = {Proc. {IEEE} Int. Conf. Robot. Autom. {(ICRA)}},
	year = {2024},
}

@article{loquercio_high_speed_2021,
	author = {Loquercio, Antonio and Kaufmann, Elia and Ranftl, Ren\'{e} and M\"{u}ller, Matthias and Koltun, Vladlen and Scaramuzza, Davide},
	title = {Learning high-speed flight in the wild},
	number = {59},
	volume = {6},
	journal = {Sci. Robot.},
	year = {2021},
}

@article{hoeller_anymal_parkour_2024,
	author = {Hoeller, David and Rudin, Nikita and Sako, Dhionis and Hutter, Marco},
	title = {{ANYmal} parkour: {L}earning agile navigation for quadrupedal robots},
	number = {88},
	volume = {9},
	journal = {Sci. Robot.},
	year = {2024},
}

@inproceedings{li_rwmu_2025,
	title = {Uncertainty-aware robotic world model makes offline model-based reinforcement learning work on real robots},
	author = {Li, Chenhao and Krause, Andreas and Hutter, Marco},
	booktitle = {Proc. ICLR Workshop World Models},
	year = {2026},
}

@article{nan_efficient_mbrl_2025,
	title = {Efficient model-based reinforcement learning for robot control via online optimization},
	note = {early access},
	author = {Nan, Fang and Ma, Hao and Guan, Qinghua and Hughes, Josie and Muehlebach, Michael and Hutter, Marco},
	journal = {Int. J. Robot. Res.},
	year = {2026},
}

@inproceedings{romero_dream_2025,
	title = {Dream to fly: {M}odel-based reinforcement learning for vision-based drone flight},
	author = {Romero, Angel and Shenai, Ashwin and Geles, Ismail and Aljalbout, Elie and Scaramuzza, Davide},
	booktitle = {Proc. {IEEE} Int. Conf. Robot. Autom. {(ICRA)}},
	year = {2026},
	pages = {15983--15990},
}

@article{sutton_dyna_1991,
	title = {{Dyna}, an integrated architecture for learning, planning, and reacting},
	pages = {160--163},
	number = {4},
	volume = {2},
	journal = {ACM SIGART Bull.},
	author = {Sutton, Richard S.},
	year = {1991},
}

@inproceedings{janner_when_2019,
	title = {When to trust your model: {M}odel-based policy optimization},
	booktitle = {Proc. Adv. Neural Inf. Process. Syst. {(NeurIPS)}},
	author = {Janner, Michael and Fu, Justin and Zhang, Marvin and Levine, Sergey},
	year = {2019},
}

@inproceedings{haarnoja_soft_2018,
	title = {Soft actor-critic: {O}ff-policy maximum entropy deep reinforcement learning with a stochastic actor},
	pages = {1861--1870},
	booktitle = {Proc. Int. Conf. Mach. Learn. {(ICML)}},
	author = {Haarnoja, Tuomas and Zhou, Aurick and Abbeel, Pieter and Levine, Sergey},
	year = {2018},
}

@software{jax2018github,
	author = {Bradbury, James and Frostig, Roy and Hawkins, Peter and Johnson, Matthew James and Leary, Chris and Maclaurin, Dougal and Necula, George and Paszke, Adam and Vander{P}las, Jake and Wanderman-{M}ilne, Skye and Zhang, Qiao},
	title = {{JAX}: {C}omposable transformations of {Python}+{NumPy} programs},
	url = {https://github.com/jax-ml/jax},
	year = {2018},
}

@inproceedings{freeman_brax_2021,
	title = {{Brax} -- {A} differentiable physics engine for large scale rigid body simulation},
	booktitle = {Proc. NeurIPS Datasets Benchmarks Track},
	author = {Freeman, C. Daniel and Frey, Erik and Raichuk, Anton and Girber, Sertan and Mordatch, Igor and Bachem, Olivier},
	year = {2021},
}

@article{menn_preferential_2026,
	title = {Preferential {Bayesian} optimization with crash feedback},
	pages = {4299--4306},
	volume = {11},
	number = {4},
	journal = {{IEEE} Robot. Autom. Lett.},
	author = {Menn, Johanna and Stenger, David and Trimpe, Sebastian},
	year = {2026},
}

@inproceedings{Frauenknecht2023DataefficientDR,
  title = {Data-efficient deep reinforcement learning for vehicle trajectory control},
  pages = {894--901},
  author={Bernd Frauenknecht and Tobias Ehlgen and Sebastian Trimpe},
  booktitle = {Proc. {IEEE} Int. Conf. Intell. Transp. Syst. {(ITSC)}},
  year={2023},
}

@inproceedings{bohlinger_gait_2025,
	title = {Gait in eight: {E}fficient on-robot learning for omnidirectional quadruped locomotion},
	pages = {8790--8797},
	booktitle = {Proc. {IEEE}/RSJ Int. Conf. Intell. Robots Syst. {(IROS)}},
	author = {Bohlinger, Nico and Kinzel, Jonathan and Palenicek, Daniel and Antczak, Lukasz and Peters, Jan},
	year = {2025},
}

@article{hildisch_drive_2025,
	title = {Drive fast, learn faster: {O}n-board {RL} for high performance autonomous racing},
	journal = {Reinforcement Learn. J.},
	author = {Hildisch, Benedict and Ghignone, Edoardo and Baumann, Nicolas and Hu, Cheng and Carron, Andrea and Magno, Michele},
	year = {2025},
}

@inproceedings{rothfuss_bridging_2024,
	title = {Bridging the sim-to-real gap with {Bayesian} inference},
	pages = {10784--10791},
	booktitle = {Proc. {IEEE}/RSJ Int. Conf. Intell. Robots Syst. {(IROS)}},
	author = {Rothfuss, Jonas and Sukhija, Bhavya and Treven, Lenart and D{\"o}rfler, Florian and Coros, Stelian and Krause, Andreas},
	year = {2024},
}

@inproceedings{xiao_anycar_2025,
	title = {{AnyCar} to anywhere: {L}earning universal dynamics model for agile and adaptive mobility},
	pages = {8819--8825},
	booktitle = {Proc. {IEEE} Int. Conf. Robot. Autom. {(ICRA)}},
	author = {Xiao, Wenli and Xue, Haoru and Tao, Tony and Kalaria, Dvij and Dolan, John M. and Shi, Guanya},
	year = {2025},
}

@inproceedings{kalaria_agile_2025,
	title = {Agile mobility with rapid online adaptation via meta-learning and uncertainty-aware {MPPI}},
	pages = {16626--16632},
	booktitle = {Proc. {IEEE} Int. Conf. Robot. Autom. {(ICRA)}},
	author = {Kalaria, Dvij and Xue, Haoru and Xiao, Wenli and Tao, Tony and Shi, Guanya and Dolan, John M.},
	year = {2025},
}

@inproceedings{xue_learning_2024,
	title = {Learning model predictive control with error dynamics regression for autonomous racing},
	pages = {13250--13256},
	booktitle = {Proc. {IEEE} Int. Conf. Robot. Autom. {(ICRA)}},
	author = {Xue, Haoru and Zhu, Edward L. and Dolan, John M. and Borrelli, Francesco},
	year = {2024},
}

@article{lin_invariant_2020,
	title = {Invariant transform experience replay: {D}ata augmentation for deep reinforcement learning},
	pages = {6615--6622},
	number = {4},
	volume = {5},
	journal = {{IEEE} Robot. Autom. Lett.},
	author = {Lin, Yijiong and Huang, Jiancong and Zimmer, Matthieu and Guan, Yisheng and Rojas, Juan and Weng, Paul},
	year = {2020},
}

@article{kabzan_learning_2019,
	title = {Learning-based model predictive control for autonomous racing},
	pages = {3363--3370},
	volume = {4},
	number = {4},
	journal = {{IEEE} Robot. Autom. Lett.},
	author = {Kabzan, Juraj and Hewing, Lukas and Liniger, Alexander and Zeilinger, Melanie N.},
	year = {2019},
}

@inproceedings{kapania_path_2015,
	title = {Path tracking of highly dynamic autonomous vehicle trajectories via iterative learning control},
	pages = {2753--2758},
	booktitle = {Proc. Amer. Control Conf. {(ACC)}},
	author = {Kapania, Nitin R. and Gerdes, J. Christian},
	year = {2015},
}

@inproceedings{liao_supermimic_2026,
	title = {{SuperMimic}: Scaling humanoid whole-body control with one differentiable world model},
	author = {Liao, Qiayuan and Shao, Yiyang and Long, Junfeng and Zakka, Kevin and Horowitz, Roberto and Abbeel, Pieter and Sreenath, Koushil},
	booktitle = {Proc. Conf. Robot Learn. {(CoRL)}},
	year = {2026},
}
\end{document}